# From Phase Gradients to Creeping Landslides: Regional Screening via Gradient Integration and Synthetic Training Data

Ruixuan Zhang, Roberto Tomás, Haipeng Yu, Zhaojun Pang, and Wu Zhu, *Senior Member, IEEE*

***Abstract*—Multi-temporal interferometric synthetic aperture radar (MT-InSAR) generally relies on pair-by-pair phase unwrapping and manual quality control, whose high time and labor costs hinder efficient regional-scale identification of creeping landslide hazards. We propose an automatic identification method based on the integration of stacked wrapped phase gradients. First, the stacked gradients are integrated using bilateral normal integration (BiNI), the elevation-related background phase is removed through local robust fitting with a digital elevation model (DEM), and the residual phase is weighted by posterior probability to suppress noise, yielding the deformation intensity. Second, landslide outlines from the Italian Landslide Inventory (IFFI) are used as morphological constraints to synthesize labeled training samples at the phase level. Finally, the SegMAN-T model automatically segments landslide hazards. Experiments show that the deformation intensity inversion effectively suppresses the background phase while preserving landslide morphology, and that the model trained solely on synthetic samples transfers directly to real data without manual annotation, achieving an intersection over union (IoU) of 84.50% in the real-data evaluation area. Applied to the Longyangxia–Liujiaxia reach of the upper Yellow River, the method identified 589 creeping landslide hazards covering approximately 112.29 $km^2$ by combining ascending and descending results. Excluding the interferogram generation time common to both methods, computing the deformation intensity required only 0.89% of the processing time of small baseline subset InSAR (SBAS-InSAR). The proposed method thus provides an efficient tool for regional screening of creeping landslides and helps prioritize key areas for detailed investigation and geohazard risk mitigation.**

## I. INTRODUCTION

CREEPING landslides move slowly and are therefore difficult to detect, with deformation lasting for years [1]. Long-term creep can damage infrastructure such as roads and buildings [2], [3], and may evolve into rapid failure when triggered by rainfall, earthquakes or other factors [4], [5], causing severe losses of life and property [6]. Therefore, timely and comprehensive identification of creeping landslide hazards is of great importance for geohazard risk assessment and disaster prevention and mitigation.

Because creep is a long-lasting process, previous studies have mainly relied on ground-based instruments such as inclinometers and crackmeters for continuous observation [7], [8]. These methods provide high accuracy and continuous monitoring, but they require the monitoring targets to be known in advance, are costly to install and maintain, require physical access to the area of risk, and have limited spatial coverage, making them unsuitable for regional-scale hazard surveys [9]. Although optical remote sensing enables automatic identification of landslides over large areas [10], it is mainly based on the identification and mapping of surface geomorphological features, making it difficult to detect creeping landslides that are still in a slow-deformation stage. Interferometric synthetic aperture radar (InSAR) offers wide coverage, all-day and all-weather imaging, and periodic repeat observations, providing an opportunity for regular, long-term monitoring of surface deformation over large areas [11], [12].

Multi-temporal InSAR (MT-InSAR) techniques, represented by persistent scatterer InSAR (PS-InSAR) [13] and small baseline subset InSAR (SBAS-InSAR) [14], have been widely used

This work was supported in part by the National Natural Science Foundation of China under Grant 42474051; in part by the Key R&D Program of Yunnan Province under Grants 202403AA080011 and 202603AG380001; in part by the Shaanxi Provincial Key R&D Program under Grant 2026CY-ZDGG-89; in part by the Fundamental Research Funds for the Central Universities, CHD under Grants 300102265302 and 300102265717; in part by the Local Service Special Project of the Shaanxi Provincial Department of Education under Grant 25JE004; in part by the National Key R&D Program of China under Grant 2023YFC3008402; in part by the Natural Science Basic Research Plan in Shaanxi Province of China under Grant 2023-JC-JQ-24; in part by the ESA-MOST China DRAGON-6 (ref. 95355) project; and in part by the funding scheme of the European Commission, Marie Skłodowska-Curie Actions Staff Exchanges in the frame of the project UPGRADE – GA 101131146. (*Corresponding author: Wu Zhu.*)

Ruixuan Zhang and Zhaojun Pang are with the School of Geological Engineering and Geomatics and the Big Data Center for Geosciences and Satellites, Chang’an University, Xi’an 710054, China, and also with the Department of Civil Engineering, University of Alicante, Alicante 03080, Spain (e-mail: rx.zhang@chd.edu.cn; pzjun@chd.edu.cn).

Roberto Tomás is with the Department of Civil Engineering, University of Alicante, Alicante 03080, Spain (e-mail: roberto.tomas@ua.es).

Haipeng Yu is with the School of Geological Engineering and Geomatics and the Big Data Center for Geosciences and Satellites, Chang’an University, Xi’an 710054, China (e-mail: yuhp@chd.edu.cn).

Wu Zhu is with the School of Geological Engineering and Geomatics, the State Key Laboratory of Loess Science, and the Engineering Research Center of Highway Infrastructure Digitization, Ministry of Education, Chang’an University, Xi’an 710054, China (e-mail: zhuwu@chd.edu.cn).

for regional detection of creeping landslides [15], [16], and have played an important role in retrieving landslide kinematics, identifying deformation evolution stages and analyzing post-failure deformation [17], [18], [19], [20]. However, conventional InSAR processing generally requires phase unwrapping of each interferogram [21], [22], and pair-by-pair unwrapping and time-series inversion are computationally intensive. In mountainous areas with rugged terrain and severe decorrelation, the unwrapping results also require manual inspection and quality control, which further increases time and labor costs and makes it difficult to meet the demand for rapid hazard identification over large areas [23]. Phase gradient stacking (PGS) provides a fast, unwrapping-free route for data production.

PGS directly computes phase differences between adjacent pixels in wrapped interferograms and stacks them in the time domain, thereby avoiding phase unwrapping while suppressing part of the randomly distributed noise [24]. In recent years, PGS has gradually been applied to landslide identification. For example, Fu et al. [25] combined stacked phase gradients with Attention-YOLOv3 to automatically detect creeping landslides over large areas; Zhang et al. [26] proposed an improved PGS method to further enhance the representation of deformation; and Lv et al. [27] combined the gradient magnitude with slope-constrained clustering to achieve large-scale landslide detection in the Sichuan–Tibet region. However, phase gradients reflect the spatial rate of change of deformation; they are sensitive to high-gradient boundaries but respond weakly to the overall motion within the slope body. Moreover, local deformation is intermixed with noise and topography-related signals, which hampers pixel-level landslide identification.

Recovering a continuous and clean deformation field from stacked phase gradients is key to the fine identification of creeping landslides, and integration is an important means to achieve this goal [28]. However, the stacked gradient field is generally not strictly curl-free, and conventional global integration [29], [30] smoothly distributes this inconsistency over the entire area, causing deformation signals to shift and spread outward. In addition, integration also recovers signals of other components, such as tropospheric delay, among which the stratified tropospheric component is dominant; together, these components constitute the background phase in the integrated phase and mask local deformation signals to some extent.

Accordingly, building on bilateral normal integration (BiNI) [31], we propose an automatic identification method for creeping landslide hazards based on the integration of stacked wrapped phase gradients. The main contributions are as follows:

1) An unwrapping-free deformation intensity inversion method is proposed. BiNI is applied to stacked wrapped phase gradients to achieve edge-preserving deformation reconstruction without phase unwrapping. Combined with a full-scene mosaicking workflow, local robust background fitting assisted by a digital elevation model (DEM) and posterior weighting of the residual phase, the method suppresses the background phase while effectively preserving the deformation signals.
2) A morphology-constrained synthetic sample generation strategy for annotation-free learning is constructed. To address the scarcity of labeled InSAR samples, landslide outlines from the Italian Landslide Inventory (IFFI) [32] are used as morphological constraints to synthesize labeled training samples. Trained solely on synthetic samples, the SegMAN-T model requires no manual annotation for training and achieves an intersection over union (IoU) of 84.50% in the real-data evaluation area.
3) Regional-scale application is achieved, and the potential value of public interferometric products is further explored. Joint ascending–descending mapping along the Longyangxia–Liujiaxia reach of the upper Yellow River identified 589 creeping landslide hazards, which are concentrated mainly between the Lajishan fault zone and the Xi Qinling–Jishishan fault zone. Furthermore, applying the method to publicly available LiCSAR (Looking Into Continents from Space with Synthetic Aperture Radar) interferometric products shows that the regional distribution of landslide hazards can be obtained at low cost, indicating its potential for large-scale hazard screening.

The remainder of this paper is organized as follows. Section II introduces the study area and data. Section III describes the proposed method. Section IV evaluates the deformation intensity and the identification performance of different models. Section V discusses the key processing steps, regional applications, and advantages and limitations of the method. Section VI presents the main conclusions.

## II. Study Area and Data

The study area is located along the Longyangxia–Liujiaxia reach of the upper Yellow River, spanning 100.162°E–103.414°E and 35.623°N–36.351°N, with an area of approximately 10,032 $km^2$ (Fig. 1). It lies in the transition zone between the northeastern margin of the Tibetan Plateau and the Loess Plateau, where intense tectonic activity, mountain uplift and the development of intermontane basins have produced a landscape of alternating bedrock gorges and sedimentary basins, providing favorable conditions for the development of creeping landslides [33], [34], [35].

Sentinel-1 C-band Interferometric Wide (IW) swath mode single-look complex (SLC) synthetic aperture radar (SAR) images acquired from January 2017 to June 2023 were used, covering 34 bursts in total. The coverage of the ascending and descending data is shown in Fig. 1, and the data parameters are listed in Table I.

TABLE I
SAR Data Parameters

| Orbit direction | Path | Sub-swath | Bursts | Images |
| --- | --- | --- | --- | --- |
| Ascending | 26 | IW2/IW3 | 6 | 172 |
| Ascending | 128 | IW1/IW2/IW3 | 11 | 187 |
| Descending | 33 | IW1/IW2 | 9 | 186 |
| Descending | 135 | IW1/IW2/IW3 | 8 | 169 |

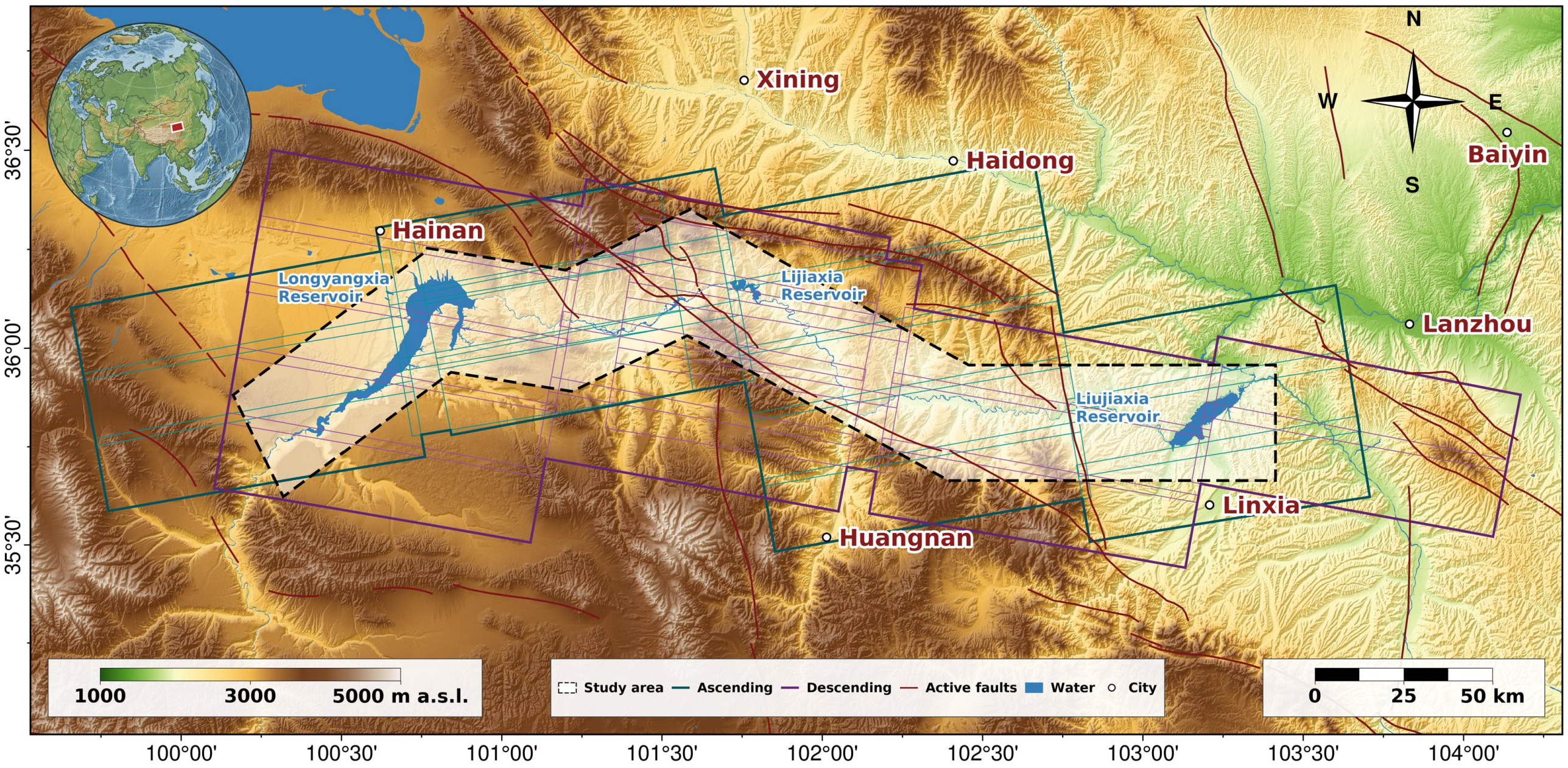

Fig. 1. Study area and data coverage.

## III. METHODS

The proposed method consists of three components: deformation intensity inversion, synthetic sample generation and automatic identification (Fig. 2). First, differential InSAR (D-InSAR) [36] is used to generate a series of wrapped interferograms, and the wrapped phase gradients of all interferograms are stacked. The integrated phase is then reconstructed using BiNI, the elevation-related background phase is removed with the aid of a DEM, and the residual phase is weighted by posterior probability, yielding a deformation intensity that characterizes slow deformation activity without pair-by-pair phase unwrapping (Fig. 2(a)). Second, using landslide outlines from IFFI [37] as morphological constraints, labeled training samples are synthesized at the phase level, so that the semantic segmentation model can be trained without manual annotation (Fig. 2(b)). Finally, SegMAN-T [38] is adopted as the segmentation model; after training on the synthetic samples, it performs pixel-wise inference on the real deformation intensity to automatically identify creeping landslide hazards at the regional scale (Fig. 2(c)).

### *A. Deformation Intensity Inversion*

Interferograms are generated with maximum temporal and spatial baselines of 48 days and 150 m, respectively; only the temporal limit is relaxed, for the minimum number of pairs needed to keep the network connected. First, for the complex observations $S_1 = A_1 e^{i\varphi_1}$ and $S_2 = A_2 e^{i\varphi_2}$ acquired at times $t_1$ and $t_2$, where $A$ and $\varphi$ denote the amplitude and phase, respectively, the complex interferogram is obtained by complex conjugate multiplication as $Z_{12} = S_1 {S_2}^* = A_1 A_2 e^{i(\varphi_1 - \varphi_2)}$ [39], [40], where $*$ denotes the complex conjugate, and the interferometric phase is $\varphi_{\text{int}} = \arg(Z_{12})$. Owing to differences in satellite position and signal propagation conditions between the two acquisitions, $\varphi_{\text{int}}$ comprises

$$\varphi_{\text{int}} = \mathcal{W}\left(\varphi_{\text{flat}} + \varphi_{\text{topo}} + \varphi_{\text{def}} + \varphi_{\text{atm}} + \varphi_{\text{noise}}\right), \tag{1}$$

where $\varphi_{\text{flat}}$, $\varphi_{\text{topo}}$, $\varphi_{\text{def}}$, $\varphi_{\text{atm}}$ and $\varphi_{\text{noise}}$ denote the flat-earth, topographic, deformation, atmospheric delay and noise phase components, respectively, and $\mathcal{W}$ is the wrapping operator.

Subsequently, two-pass D-InSAR processing is performed with the external Shuttle Radar Topography Mission (SRTM) DEM. The flat-earth phase, calculated from the orbital parameters and reference ellipsoid, and the topographic phase, simulated from the DEM and imaging geometry, are removed in the complex domain, and Goldstein filtering [41] is applied to suppress the noise phase. The resulting wrapped phase $\psi_k$ of the $k$-th interferogram therefore mainly contains two components, $\varphi_{\text{def}}$ and $\varphi_{\text{atm}}$. For C-band Sentinel-1 data, the ionospheric delay is usually small [42] and can be neglected; $\varphi_{\text{atm}}$ is thus dominated by the tropospheric delay, which is further divided into a stratified component correlated with elevation and a turbulent component related to the water vapor distribution [43]. When multiple interferograms are stacked, the former cannot be fully canceled and leaves a systematic residual, whereas the latter is approximately random in time and can be partially canceled.

The wrapped phase gradients in the east–west and north–south directions are then computed using central differences:

$$D_{k,d}(p) = \mathcal{W}[\psi_k(p + e_d) - \psi_k(p - e_d)], \tag{2}$$

where $e_d$ denotes the unit displacement in direction $d \in \{x, y\}$. The phase gradients of all interferograms in the same direction are then stacked:

$$g_d(p) = \frac{1}{2} \sum_k D_{k,d}(p). \tag{3}$$

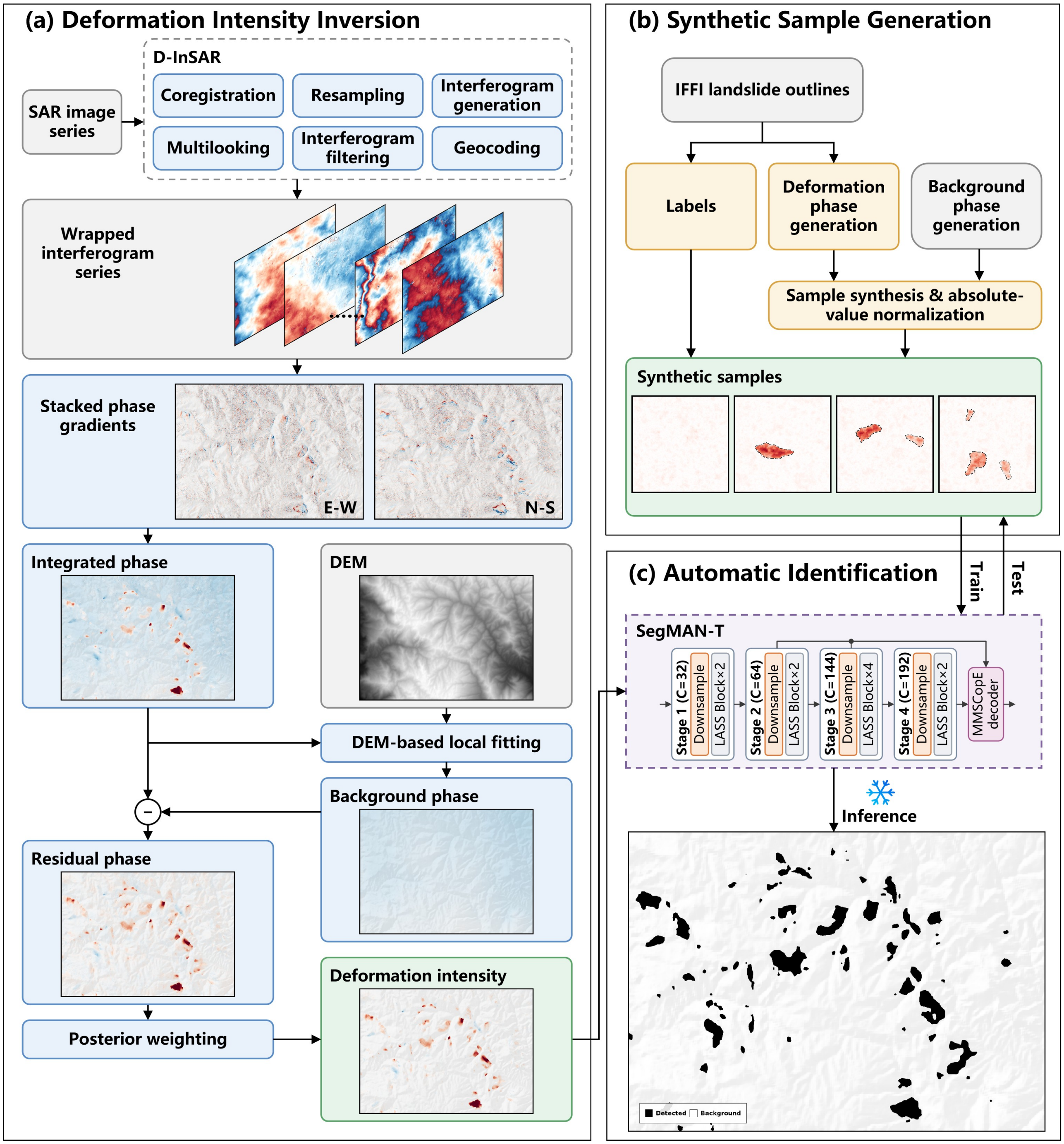

Fig. 2. Overall workflow. (a) Deformation intensity inversion; (b) synthetic sample generation; (c) automatic identification. The products of each stage are illustrated with one-year results (7 January to 21 December 2017) for a local area within the study area.

Let $\boldsymbol{g}(p) = \left[g_x(p), g_y(p)\right]^T$. Integrating $\boldsymbol{g}(p)$ recovers the relative integrated phase $I(p)$. However, the stacked gradient field is generally not strictly curl-free. Therefore, BiNI is adopted, which splits the gradient constraint in each direction into one-sided difference constraints on the positive and negative sides and assigns them adaptive weights. Specifically, the unit normal vector is first constructed from $\boldsymbol{g}(p)$:

$$\boldsymbol{n}(p) = n_z(p)\left[-g_x(p), -g_y(p), 1\right]^T, \tag{4}$$

where the vertical component of the normal vector, $n_z(p)$, is given by

$$n_z(p) = \frac{1}{\sqrt{1 + g_x(p)^2 + g_y(p)^2}}. \tag{5}$$

Within an integration window, let $\Delta_d^+ I(p) = I(p + e_d) - I(p)$ denote the forward difference at pixel $p$ in direction $d$, which corresponds to the grid edge connecting $p$ and $p + e_d$. This edge is constrained by both the positive-side gradient at its start point $p$ and the negative-side gradient at its end point $p + e_d$, with coefficients $\chi_d^+(p) = w_d^+(p) n_z^2(p)$ and $\chi_d^-(p) = w_d^-(p + e_d) n_z^2(p + e_d)$, respectively. With the weights fixed, the integrated phase is obtained by minimizing

$$\begin{aligned} \mathcal{E}(I; \boldsymbol{w}) = \sum_{p,d} \Big[ & \chi_d^+(p) \big( \Delta_d^+ I(p) - g_d(p) \big)^2 \\ & + \chi_d^-(p) \big( \Delta_d^+ I(p) - g_d(p + e_d) \big)^2 \Big]. \end{aligned} \tag{6}$$

Let $\boldsymbol{\nabla}$ be the difference matrix of the grid edges, in which each row takes −1 and +1 at the start and end points of the corresponding edge, respectively. Define $m_d(p) = \chi_d^+(p) + \chi_d^-(p)$ and $q_d(p) = \chi_d^+(p) g_d(p) + \chi_d^-(p) g_d(p + e_d)$, arrange them by edge into the vectors $\boldsymbol{m}$ and $\boldsymbol{q}$, and let $\boldsymbol{I}$ be the vector of pixel phases within the window. The sparse normal equation is then

$$\boldsymbol{\nabla}^T \operatorname{diag}(\boldsymbol{m}) \boldsymbol{\nabla} \boldsymbol{I} = \boldsymbol{\nabla}^T \boldsymbol{q}. \tag{7}$$

The coefficient matrix of (7) is a weighted graph Laplacian, which has a constant null space on each connected component. Therefore, one phase node is fixed in each connected component during the solution, and the mean of each component is removed after integration. The bilateral weights are determined by alternating iteration: the weights on both sides are initialized to 0.5, and after the current phase is obtained in each iteration, the forward difference $\Delta_d^+ I(p)$ and the backward difference $\Delta_d^- I(p) = I(p) - I(p - e_d)$ on the two sides of each pixel are computed.

The weights for the next iteration are then updated using the sigmoid function, so that the side with the larger difference receives a lower weight. With the sharpness coefficient set to $\alpha = 2$, the weights for the next iteration are

$$\begin{cases} \ell_d(p) = \alpha n_z^2(p) \left[ \big( \Delta_d^- I(p) \big)^2 - \big( \Delta_d^+ I(p) \big)^2 \right] \\ w_d^{\pm}(p) = \max \left( 10^{-10}, \operatorname{sigmoid}\big( \pm \ell_d(p) \big) \right). \end{cases} \tag{8}$$

Equation (7) is solved and the weights are updated according to (8) alternately, and the iteration stops when the relative change in the weighted energy of (6) between two successive iterations is less than $10^{-4}$.

Solving (7) directly for the full scene requires considerable memory and computation. Therefore, the full scene is divided into overlapping integration windows, and (7) is solved independently within the connected components of each window to obtain the local phases $I_j$. Because the local solutions differ by constants, merging them directly would produce steps at window boundaries; zero-point alignment and smooth mosaicking are therefore performed in sequence. A constant offset $a_j$ is introduced for each local solution:

$$\begin{cases} o_{ij} = \mathcal{S}_{p \in \Omega_{ij}} \big[ I_i(p) - I_j(p) \big] \\ \boldsymbol{a} = \underset{\boldsymbol{a}}{\arg\min} \sum_{(i,j)} \omega_{ij} \rho \big( a_j - a_i - o_{ij} \big), \end{cases} \tag{9}$$

where $\boldsymbol{a}$ is the vector of the offsets $a_j$; $\Omega_{ij}$ and $o_{ij}$ are the set of common valid pixels and the relative offset of local solutions $i$ and $j$, respectively; $\mathcal{S}$ is a statistical estimator, taken as the median to suppress local integration errors and outliers; the confidence weight is set to $\omega_{ij} = |\Omega_{ij}|$, so that pairs of local solutions with larger common areas contribute more; and the loss function is set to $\rho(u) = u^2$, which makes (9) a sparse linear least-squares problem. The aligned local phases are then smoothly mosaicked using spatial weights, and the mean of each connected region is removed to eliminate the constant that remains undetermined after alignment:

$$\begin{cases} \tilde{I}(p) = \dfrac{\sum_j \tau_j(p) \big[ I_j(p) + a_j \big]}{\sum_j \tau_j(p)} \\ I(p) = \tilde{I}(p) - \underset{q \in \mathcal{C}(p)}{\operatorname{mean}} \tilde{I}(q), \end{cases} \tag{10}$$

where $\tau_j(p)$ is the blending weight of window $j$ at pixel $p$, the summation includes only the valid local phases covering $p$, and $\mathcal{C}(p)$ is the connected mosaic region to which $p$ belongs. The integration window is set to 1536 × 1536 pixels, with a transition zone of 384 pixels between adjacent windows. Within the transition zone, sine-squared weights separable in rows and columns are used, so that the weights of overlapping windows vary smoothly and always sum to 1, thereby avoiding seams. The resulting $I(p)$ is the full-scene integrated phase.

In addition to deformation signals, $I(p)$ contains a residual trend dominated by the stratified atmospheric delay. This component is closely correlated with elevation but is also affected by local meteorological conditions and topographic relief. Therefore, a DEM-based local window fitting method is proposed to remove the background phase, and the residual phase is further weighted by posterior probability to highlight the deformation signals.

First, the DEM elevation $H$ is divided using a sliding fitting window of 256 × 256 pixels with a stride of 128 pixels. Within window $j$, the elevation is standardized using its mean $\mu_{H,j}$ and standard deviation $s_{H,j}$, giving $h_j(p) = [H(p) - \mu_{H,j}] / s_{H,j}$. The background phase within the window is described as

$$B_j(p) = \beta_{0,j} + \beta_{1,j} h_j(p), \tag{11}$$

where $B_j$ is the background phase within window $j$, and $\beta_{0,j}$ and $\beta_{1,j}$ are the intercept and elevation coefficient, respectively. Subtracting the background phase from the integrated phase gives the residual phase within the window, $R_j(p) = I(p) - B_j(p)$.

Iteratively reweighted robust ridge regression is used to estimate $\boldsymbol{\beta}_j = [\beta_{0,j}, \beta_{1,j}]^T$. Let each row of the design matrix $\boldsymbol{X}$ be $[1, h_j(p)]$, let $\boldsymbol{y}$ be the corresponding integrated phase vector, and let $\boldsymbol{V}^{(t)} = \operatorname{diag}(\nu_p^{(t)})$ be the weight matrix at iteration $t$. The regression coefficients are then updated as

$$\boldsymbol{\beta}^{(t+1)} = \big( \boldsymbol{X}^T \boldsymbol{V}^{(t)} \boldsymbol{X} + \lambda \boldsymbol{E} \big)^{-1} \boldsymbol{X}^T \boldsymbol{V}^{(t)} \boldsymbol{y}, \tag{12}$$

where $\boldsymbol{E}$ is the identity matrix and $\lambda = 0.05$ is the ridge regularization coefficient. The initial estimate $\boldsymbol{\beta}^{(0)}$ is obtained by equally weighted ridge regression. For the current residual $\boldsymbol{r}^{(t)} = \boldsymbol{y} - \boldsymbol{X} \boldsymbol{\beta}^{(t)}$, the robust scale $\kappa^{(t)}$ is estimated using the median absolute deviation (MAD):

$$\kappa^{(t)} = \max\left[0.05, \theta \operatorname*{median}_{p} \left| r_p^{(t)} - \operatorname*{median}_{q} r_q^{(t)} \right| \right], \tag{13}$$

where $\theta = 1.4826$. $\kappa^{(t)}$ reflects the fluctuation level of the residuals in the stable background, and the cutoff threshold $\delta^{(t)} = 4.685\kappa^{(t)}$ is used to reduce the weights of pixels with large residuals. Huber-type weights are used in the first five iterations to obtain a stable initial background estimate, and Tukey biweights are used thereafter to exclude residuals exceeding the threshold:

$$\nu_p^{(t)} = \begin{cases} \min\left(1, \dfrac{1.25\delta^{(t)}}{\max(|r_p^{(t)}|, 0.01)}\right), & 0 \le t < 5 \\ \left[\max\left(0, 1 - \left(\dfrac{r_p^{(t)}}{\delta^{(t)}}\right)^2\right)\right]^2, & t \ge 5. \end{cases} \tag{14}$$

After the iterations, the residual phase $R_j(p)$ of each window is obtained from the final regression coefficients. Because the fitting windows overlap, these residual phases are averaged with weights to obtain the full-scene residual phase:

$$R(p) = \frac{\sum_j \eta_j(p) R_j(p)}{\sum_j \eta_j(p)}, \tag{15}$$

where $\eta_j(p) = \max[10^{-3}, T_{0.7}(\zeta_r) T_{0.7}(\zeta_c)]$ is the blending weight constructed from the Tukey window, $T_{0.7}$ is the one-dimensional Tukey window with a shape parameter of 0.7, and $\zeta_r$ and $\zeta_c$ are the normalized row and column positions within the window, respectively.

After background removal, $R(p)$ still contains noise, so posterior weighting is applied to further highlight the deformation signals. Within each fitting window, most pixels lie in stable areas and have residual phases close to zero, whereas a small number of deforming pixels have large amplitudes, giving the distribution heavy tails. Accordingly, a mixture model of two zero-mean Gaussian components is used to describe the distribution of the residual phase $x$ within the window:

$$f_j(x) = \xi_{n,j} \mathcal{N}(x; 0, v_{n,j}) + \xi_{b,j} \mathcal{N}(x; 0, v_{b,j}), \tag{16}$$

where the subscripts $n$ and $b$ denote the narrow and broad components, which correspond to residual fluctuations of the stable background and potential deformation, respectively; $\xi$ and $v$ are the mixing proportion and variance, respectively, satisfying $\xi_{n,j} + \xi_{b,j} = 1$ and $v_{n,j} \le v_{b,j}$.

The expectation–maximization (EM) algorithm is used to iteratively estimate the mixing proportions and variances. After convergence, the posterior probability that each residual belongs to the broad component is

$$P_j(p) = \frac{\xi_{b,j} \mathcal{N}(R_j(p); 0, v_{b,j})}{\xi_{n,j} \mathcal{N}(R_j(p); 0, v_{n,j}) + \xi_{b,j} \mathcal{N}(R_j(p); 0, v_{b,j})}. \tag{17}$$

The posterior probabilities of all windows are averaged using the same blending weights $\eta_j(p)$ as in (15) to obtain the full-scene posterior probability $\overline{P}(p)$, which is multiplied pixel by pixel with the residual phase to obtain the deformation intensity $\Phi(p)$:

$$\Phi(p) = R(p)\overline{P}(p). \tag{18}$$

## *B. Synthetic Sample Generation*

In the deformation intensity $\Phi(p)$, stable areas appear as a low-amplitude, randomly fluctuating background, whereas creeping landslides appear as continuous high-amplitude patches consistent with slope morphology. The identification task can therefore be regarded as segmenting high-amplitude areas with landslide morphology from the background, and sample synthesis does not need to simulate the physical process of deformation. Accordingly, training samples are synthesized at the phase level using IFFI landslide outlines as morphological constraints (Fig. 2(b)).

IFFI is compiled according to unified standards and released through the IdroGEO platform [44], from which the outlines of slide-type and slow flow-type landslides in the 20 regions of Italy are selected. The samples are synthesized in three steps. First, 0 to 3 randomly flipped and translated landslide outlines are placed in each patch. Second, smooth Gaussian random fields at three spatial scales, corresponding to the large-scale residual trend, medium-scale undulations and small-scale noise, are superimposed to generate the background phase. Finally, the deformation phase is generated within each outline: a base profile that increases inward from the edge is constructed according to the distance of each pixel from the outline boundary and is then multiplied by a smooth random texture to introduce local undulations. The absolute value of the synthesized phase is clipped at its 99.9th percentile, normalized by this value to [0, 1] and used as the network input, which reduces the difference in numerical scale from real data.

A total of 1000 samples of 256 × 256 pixels are generated, with 800, 100 and 100 samples in the training, validation and test sets, respectively. The numbers of samples containing 0, 1, 2 and 3 landslides are 200, 480, 160 and 160, respectively, giving 1280 landslide instances in total. The two landslide types each account for half of the instances, and the outline areas range from 350 to 5973 pixels.

## *C. Automatic Identification*

In $\Phi(p)$, landslides differ from the background mainly in boundary morphology and regional numerical anomalies, so the identification model needs to both encode local details and model global context. Commonly used semantic segmentation models can be divided into three categories: convolutional neural networks (CNNs) [45], Transformers [46] and state space models (SSMs) [47] (Fig. 3).

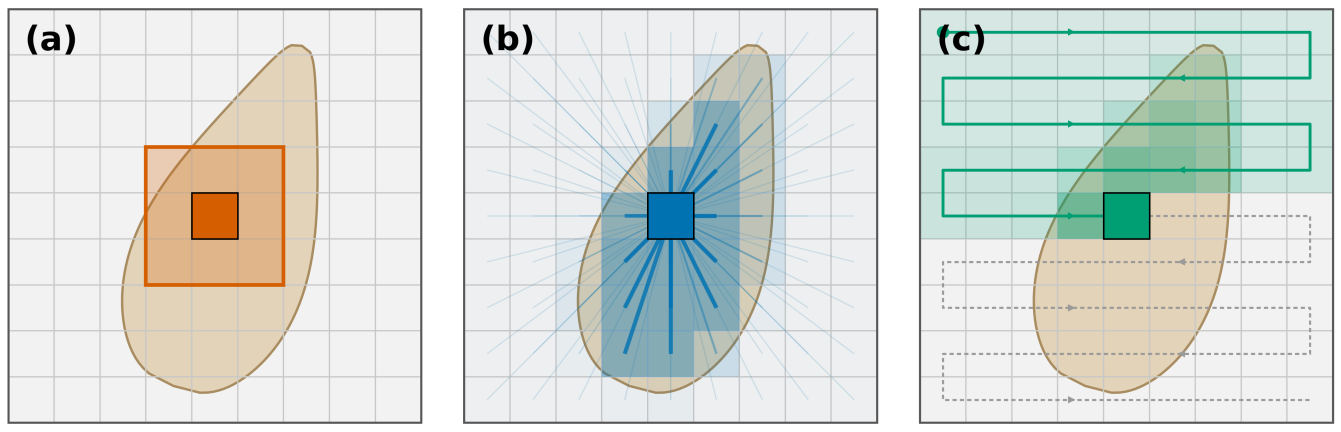

Fig. 3. Schematic of how the three types of segmentation architectures model the context of a target pixel. (a) CNN; (b) Transformer; (c) SSM (Mamba).

CNNs extract local features through convolution, but their effective receptive field is limited, making it difficult to model long-range dependencies [48]. Transformers directly capture global context through self-attention [49], but the computational complexity of global self-attention grows quadratically with the number of tokens. SSMs, represented by Mamba, obtain a global receptive field with linear complexity through multi-directional selective scanning [50], making them suitable for large-area inference.

The Mamba-based SegMAN-T is adopted as the identification model. It consists of a hierarchical encoder and a Mamba-based multi-scale context extraction (MMSCopE) decoder, as shown in Fig. 4. The encoder contains four stages, each of which first reduces the spatial resolution and increases the number of channels through downsampling and then stacks local attention and state space (LASS) blocks to extract features. The multi-scale features output by the last three stages are fed together into the decoder to generate a pixel-wise segmentation map of the same size as the input (Fig. 4(a)).

The LASS block is the basic unit of the encoder. As shown in Fig. 4(b), it consists of a LASS token mixer and a feedforward network (FFN), both of which use pre-normalization and residual connections. The token mixer first aggregates the local neighborhood information of each pixel through neighborhood attention to capture details such as landslide boundaries and morphology. It then establishes dependencies across the entire feature map through 2-D selective scanning (SS2D), whose output is added to its input and fused by a $1 \times 1$ convolution. In the fourth stage, SS2D is replaced by global attention. The local and global mechanisms correspond to the boundary morphology cues and regional anomaly cues, respectively, that are needed to identify landslides in $\Phi(p)$.

The structure of the MMSCopE decoder is shown in Fig. 4(c). The features of the last three stages are projected to a uniform number of channels by $1 \times 1$ convolutions, with those of stages 3 and 4 upsampled to the resolution of stage 2, and are then concatenated and fused. Meanwhile, global average pooling (GAP) is applied to the deepest features to extract image-level semantics. The fused features then enter the MMSCopE module, where three parallel branches convert them into features with the same resolution but different receptive fields; two of the branches use PixelUnshuffle to transfer spatial information to the channel dimension, thereby reducing the information loss caused by downsampling. The concatenated branch features pass sequentially through SS2D for global context modeling, an FFN, upsampling to restore the resolution, and a $1 \times 1$ convolution. The output of MMSCopE is added to the aligned features of each stage separately, and the resulting features are concatenated with this output and the globally pooled features. Finally, a multilayer perceptron (MLP) performs pixel-wise classification, and the result is upsampled to the input size.

# IV. EXPERIMENTS AND RESULTS

## *A. Effectiveness of Deformation Intensity Inversion*

To verify the effectiveness of the deformation intensity inversion workflow, simulated and real-data experiments were conducted. In the simulated experiment, 70 acquisition dates were constructed and 270 interferograms were generated with a maximum temporal baseline of 48 days. Each interferogram was superimposed with deformation phase, a stratified tropospheric component and a turbulent tropospheric component, white noise with a standard deviation of 0.1 rad was added to each acquisition, and four creeping deformation areas were set.

In the simulated experiment, the stacked phase gradients (Fig. 5(b), (c)), the gradient magnitude (Fig. 5(d)), the integrated phase $I(p)$ (Fig. 5(e)), the residual phase $R(p)$ (Fig. 5(f)) and the deformation intensity $\Phi(p)$ (Fig. 5(g)) were computed in sequence and compared with the known cumulative deformation (Fig. 5(a)) as the ground truth. To examine profile shapes, two orthogonal profiles were placed through the center of each deformation area.

The east–west and north–south stacked phase gradients (Fig. 5(b), (c)) show paired positive and negative bands on both sides of each deformation area, and the gradient magnitude (Fig. 5(d)) forms ring-shaped high-value bands along the deformation boundaries but produces no effective response inside the deformation areas. After BiNI, the integrated phase $I(p)$ (Fig. 5(e)) recovers the overall shapes of the four deformation areas, but the background contains large-scale topography-related undulations, the profiles deviate clearly from zero outside the deformation areas, and the peak of area 2 is underestimated (about −68.4 rad versus a true value of −79.8 rad). After DEM-based local background fitting, the topography-related trend in the residual phase $R(p)$ (Fig. 5(f)) is markedly weakened. After posterior weighting of the residuals, residual fluctuations in stable areas of the deformation intensity $\Phi(p)$ (Fig. 5(g)) are largely suppressed, the profiles return to near zero outside the deformation areas, and the profile shapes inside the deformation areas closely match the ground truth.

To quantitatively evaluate reconstruction accuracy, the correlation between the results of each stage and the ground truth was computed (Fig. 6). As processing proceeds, the Pearson correlation coefficient between the reconstructed phase and the ground truth increases from 0.889 for the integrated phase to 0.975 for the residual phase and reaches 0.996 for the deformation intensity.

To further test the applicability of the method to real data, interferograms from Path 128 IW2 in the study area were used. The data span from 7 January to 21 December 2017 and comprise 29 acquisition dates (Fig. 7). The east–west and north–south stacked phase gradients (Fig. 7(a), (b)) and the gradient magnitude (Fig. 7(c)) are affected by noise, making it difficult to distinguish deformation areas directly. After BiNI, the integrated phase $I(p)$ (Fig. 7(d)) contains an obvious large-scale background trend, although local deformation areas can already be preliminarily identified. After DEM-based local background fitting, the large-scale trend in the residual phase $R(p)$ (Fig. 7(e)) is largely removed and the background returns to near zero. After posterior weighting, residual fluctuations in stable areas of the deformation intensity $\Phi(p)$ (Fig. 7(f)) are further suppressed, and deformation areas appear as discrete patches with clear boundaries.

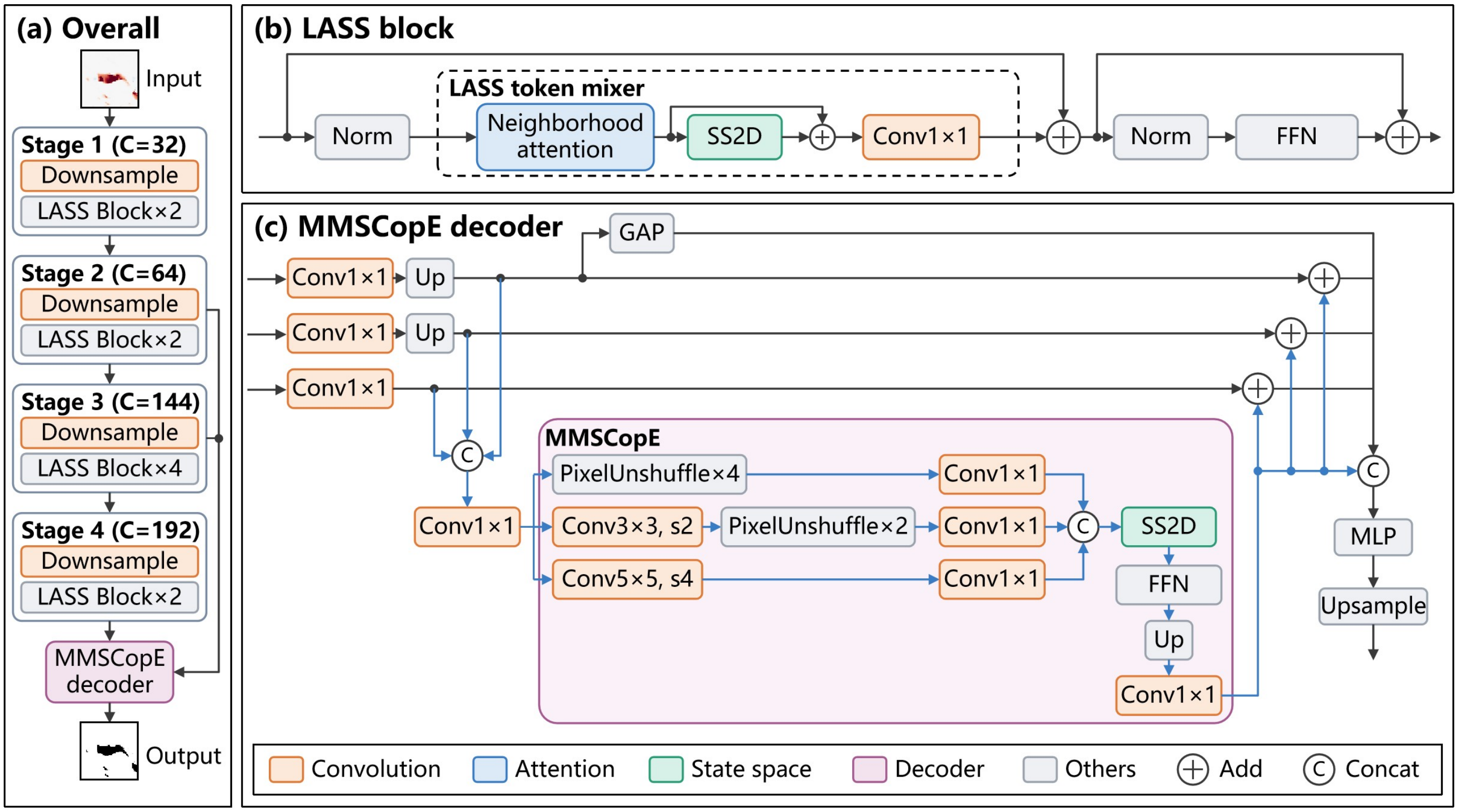

Fig. 4. Architecture of SegMAN-T. (a) Overall structure; (b) LASS block; (c) MMSCopE decoder.

In a zoomed-in area with concentrated deformation (Fig. 8), the stacked phase gradients and gradient magnitude (Fig. 8(a)–(c)) form paired positive and negative bands and ring-shaped high-value bands only along slope edges, with weak responses inside the slopes. After integration, background removal and posterior weighting (Fig. 8(d)–(f)), the deformation areas progressively appear as complete patches with clear contrast against the background.

Two landslide hazard sites marked in Fig. 7 were further analyzed (Fig. 9). The two areas show different characteristics at the gradient level. The area at point 1 has complex internal deformation with multiple local deformation differences within the slope; therefore, the stacked phase gradients (Fig. 9(a-1), (a-2)) and their magnitude (Fig. 9(a-3)) also respond substantially inside the area, and these gradient results alone can roughly delineate its extent. However, the background is contaminated by considerable noise, and the boundary between the area and its surroundings is unclear. In contrast, the deformation intensity (Fig. 9(a-6)) preserves the multiple deformation centers within the area while flattening the background outside it to near zero. The area at point 2 is dominated by overall motion, with small phase gradients inside the slope; the gradient response is concentrated along the area edges, the gradient magnitude (Fig. 9(b-3)) forms only a ring-shaped high-value band along the boundary, and a distinct hollow appears inside the area, making it difficult to delineate its complete shape. After integration (Fig. 9(b-4)), the gradient constraints at the edges are converted into a continuous areal signal and the interior gap is filled; after background removal and posterior weighting (Fig. 9(b-5), (b-6)), the deformation intensity preserves the complete shape of the area well and clearly reveals two deformation areas on its western and eastern sides.

## *B. Comparison of Automatic Identification Performance*

To quantitatively evaluate the identification performance of different segmentation models on the deformation intensity, all models were trained on the synthetic samples described above and evaluated on the synthetic test set (Test) and on the area shown in Fig. 8 (hereafter the real-data evaluation area, Real). The reference labels in the real-data evaluation area were obtained by manual annotation based on the computed deformation intensity combined with optical imagery, comprising 79 creeping landslide hazards with a total area of approximately 12.29 $km^2$.

The compared models cover three architectures. For CNNs, the classic U-Net [51], DeepLabV3+ [52] and PSPNet [53] were selected, the last two using ResNet-50 [54] as the backbone; considering the inference efficiency required for large-area mapping, the state-of-the-art lightweight model YOLO26s-sem [55] was also included. For Transformers, CCASeg-B0 [56] with MiT-B0 [57] as the encoder was selected. For SSMs, SegMAN-T, the model adopted in our method, was used.

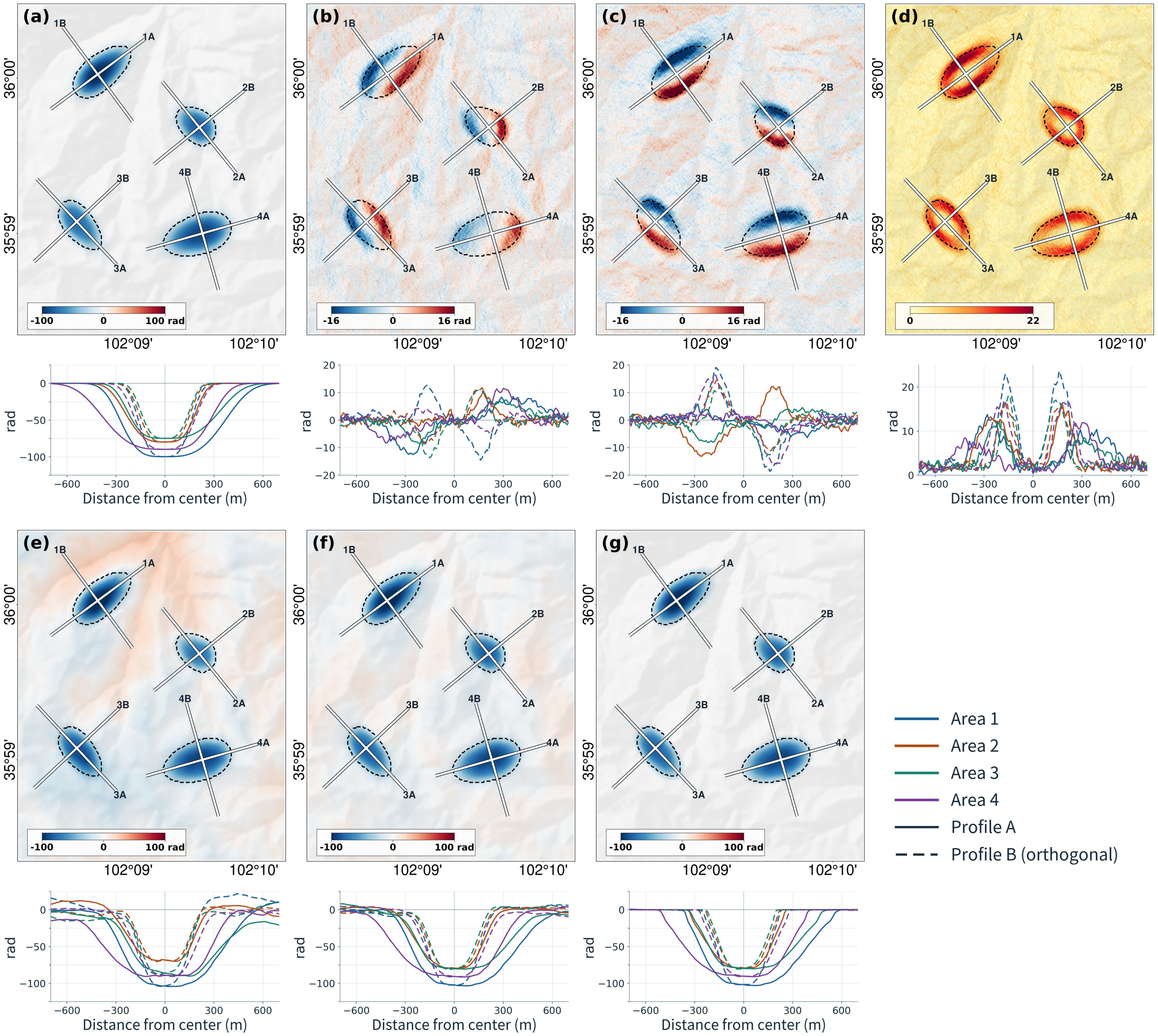

Fig. 5. Results of each processing stage in the simulated experiment. (a) True cumulative deformation, i.e., the deformation phase accumulated over all interferograms of the same network; (b), (c) east–west and north–south stacked phase gradients; (d) gradient magnitude; (e) integrated phase $I(p)$; (f) residual phase $R(p)$; (g) deformation intensity $\Phi(p)$. The panel below each map shows the corresponding eight orthogonal profiles. Black dashed lines indicate landslide boundaries.

All models used the same training protocol: 20 epochs with a batch size of 32, the AdamW optimizer with a fixed learning rate of $5.5 \times 10^{-4}$ and a weight decay of 0.01, and a loss function equal to the sum of cross-entropy and Dice losses; the epoch with the highest landslide-foreground IoU on the validation set was selected as the final weights. Training was performed with PyTorch on a single NVIDIA GeForce RTX 5080 GPU. For real-data inference, the absolute value of the deformation intensity was normalized to [0, 1] using its 99.9th percentile as the denominator; predictions were then made with a $256 \times 256$ pixel sliding window and a stride of 64 pixels, landslide probabilities in overlapping windows were fused with Hann window weights, and a threshold of 0.5 was applied to obtain binary results. Precision, recall and IoU of the landslide foreground class were used as evaluation metrics:

$$\text{Precision} = \frac{\text{TP}}{\text{TP} + \text{FP}}, \tag{19}$$

$$\text{Recall} = \frac{\text{TP}}{\text{TP} + \text{FN}}, \tag{20}$$

$$\text{IoU} = \frac{\text{TP}}{\text{TP} + \text{FP} + \text{FN}}, \tag{21}$$

where TP, FP and FN are the numbers of correctly identified, falsely identified and missed landslide pixels, respectively.

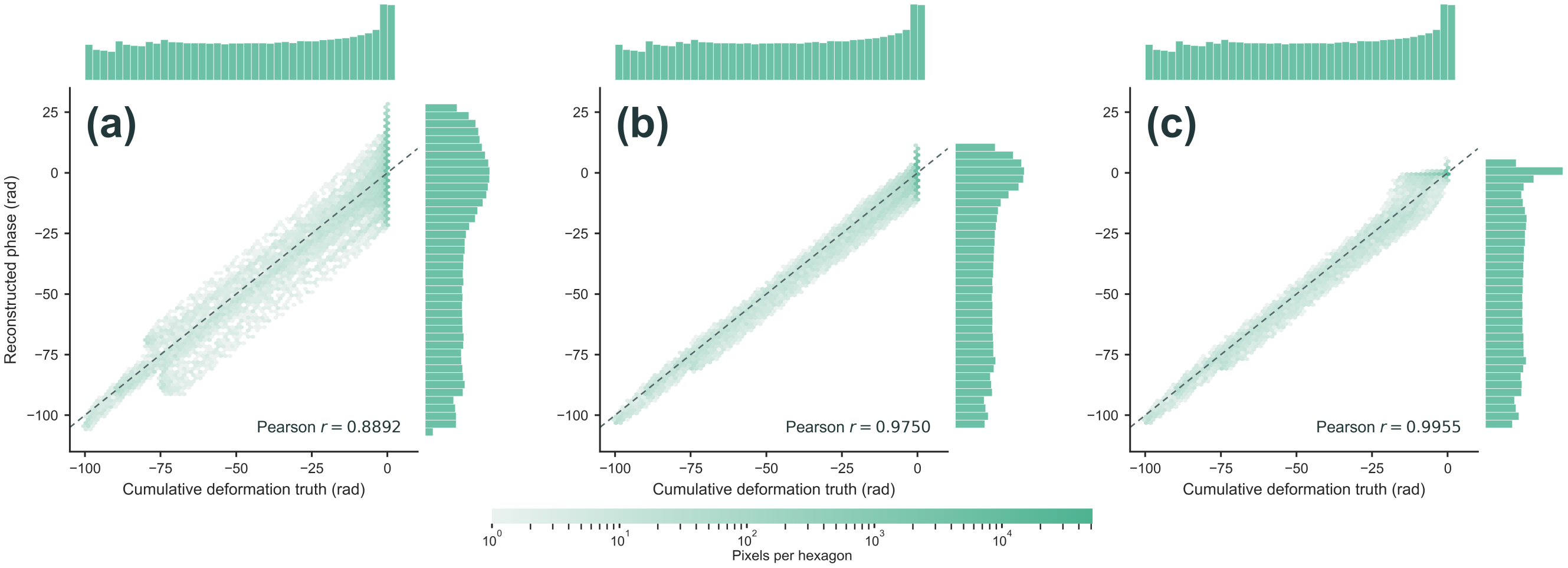

Fig. 6. Pixel-wise scatter density plots between the reconstructed phase at each stage and the true cumulative deformation. (a) Integrated phase $I(p)$; (b) residual phase $R(p)$; (c) deformation intensity $\Phi(p)$.

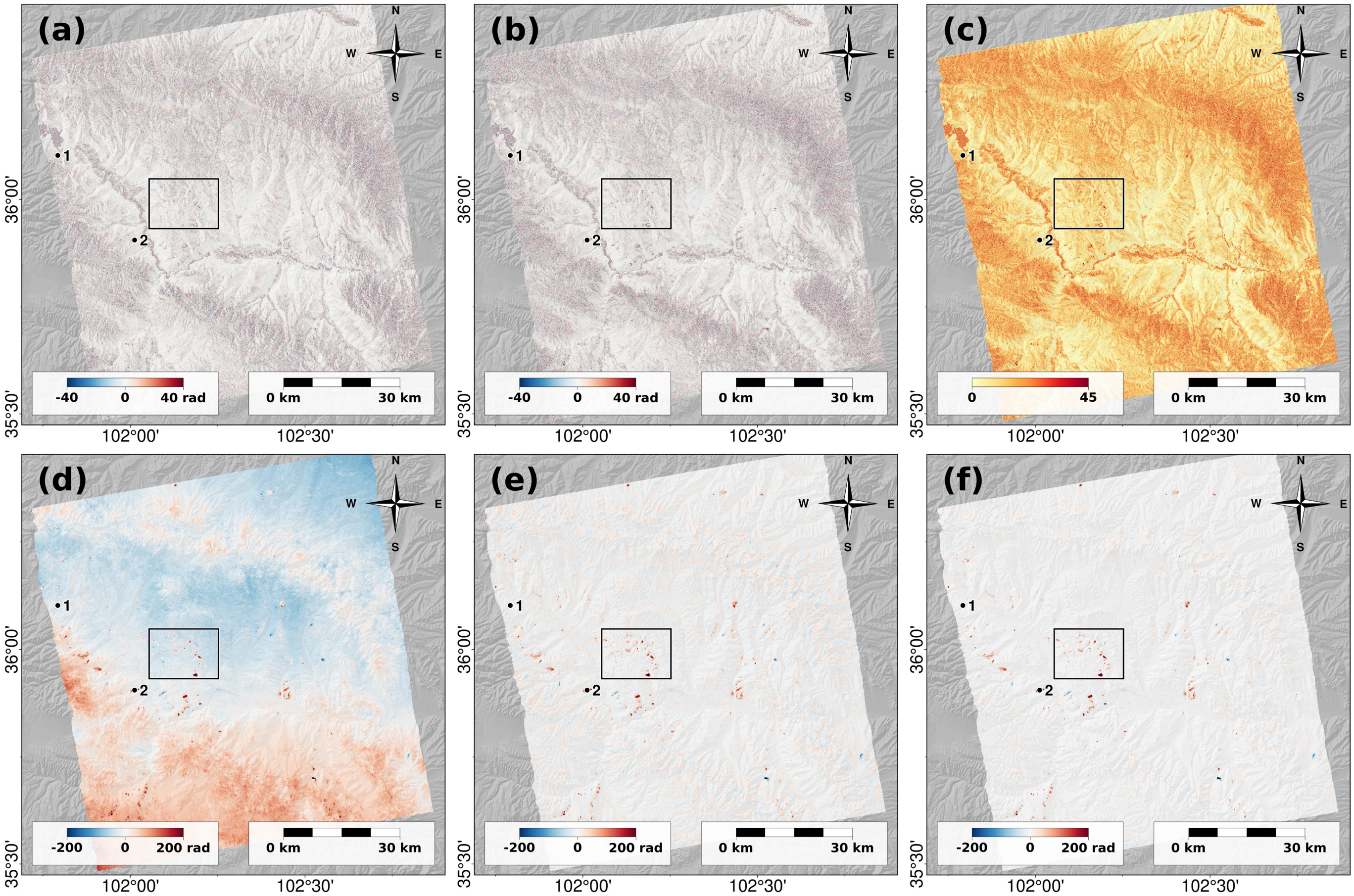

Fig. 7. Results of each processing stage for the full scene in the real-data experiment. (a), (b) East–west and north–south stacked phase gradients; (c) gradient magnitude; (d) integrated phase $I(p)$; (e) residual phase $R(p)$; (f) deformation intensity $\Phi(p)$. The black box indicates the extent of Figs. 8, 10 and 12, and points 1 and 2 mark the locations of the landslide hazard sites shown in Figs. 9 and 11.

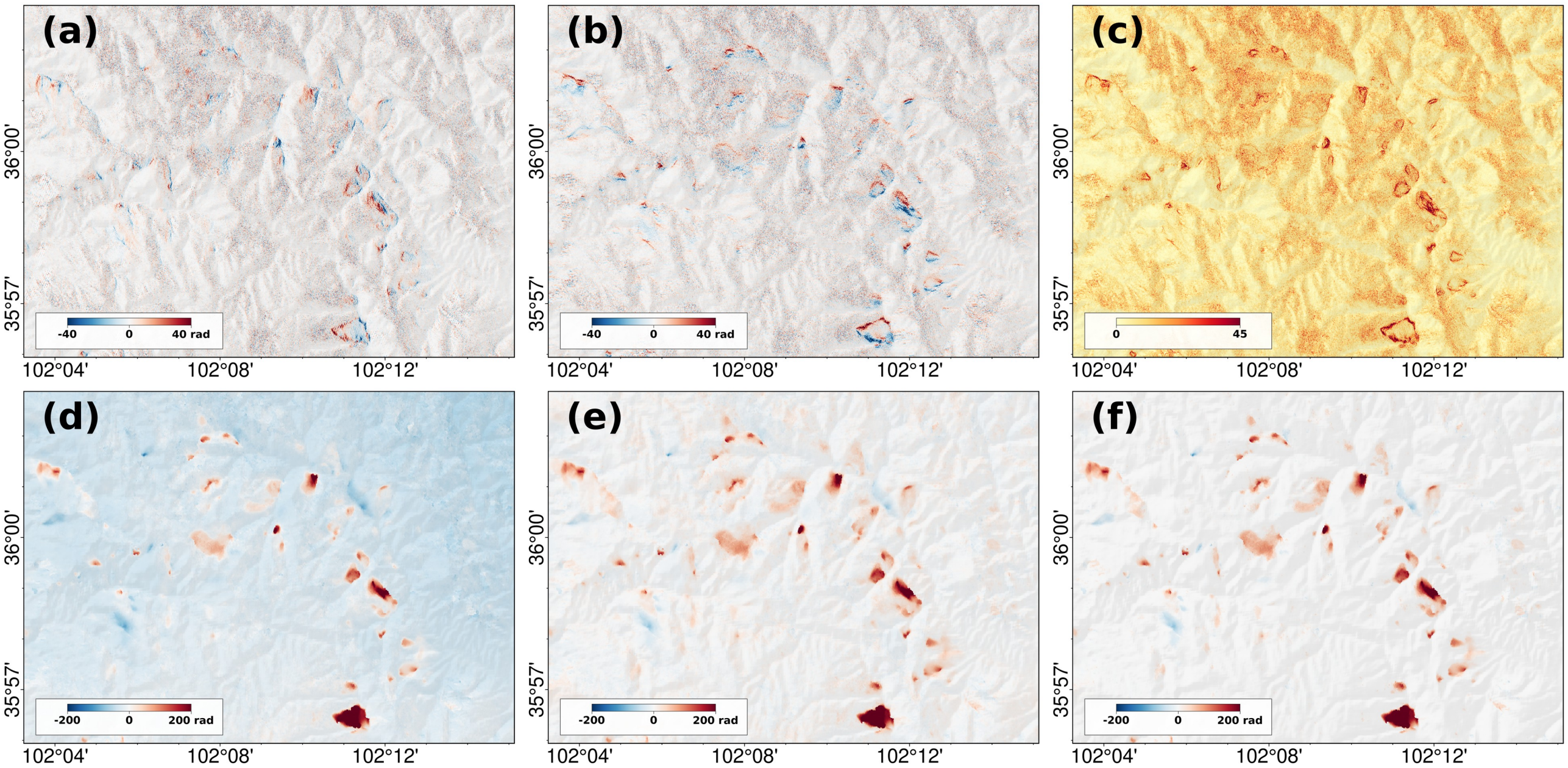

Fig. 8. Results of each processing stage in the black box of Fig. 7. Panels are as in Fig. 7.

Overall (Fig. 10), all six models identify the main deformation areas in the real-data evaluation area, indicating that models trained on synthetic samples can be transferred to the real deformation intensity. The differences among models mainly lie in missed and false detections: CNN-based models miss more small or weak landslides and produce fragmented edges for some landslides, whereas Transformer- and SSM-based models exploit context over larger ranges, reducing missed detections and yielding more complete landslide shapes. Among them, SegMAN-T shows the best overall performance.

Quantitative results are listed in Table II. On the synthetic test set, all models achieve IoU values above 91%, with SegMAN-T achieving the highest value of 96.99%. When transferred to the real-data evaluation area, the accuracy of all models decreases, with IoU ranging from 79.80% to 84.50%. In the real-data evaluation area, the IoU of the CNN-based models ranges from 79.80% to 81.23%; even though DeepLabV3+ and PSPNet incorporate multi-scale context aggregation, the improvement is limited. In contrast, CCASeg-B0 and SegMAN-T, which can model long-range dependencies, achieve 82.94% and 84.50%, respectively.

In terms of computational cost, SegMAN-T has 6.378 M parameters and 2.904 GFLOPs, comparable to YOLO26s-sem and CCASeg-B0, and only about 13.0%–20.5% of the parameters and 3.0%–3.3% of the computation of U-Net, DeepLabV3+ and PSPNet.

# V. DISCUSSION

## *A. Influence of Integration Methods*

The integration method determines how inconsistencies in the stacked gradient field are distributed and thus directly affects the spatial pattern of the deformation intensity. Therefore, Frankot–Chellappa (FC) integration and equally weighted least-squares (LS) integration were used as baselines for comparison with BiNI. FC performs a periodic Fourier projection over the entire rectangular image and solves in one step with the DC component set to zero; LS integration solves the discrete Poisson equation on the valid edge graph of each integration window. To exclude the influence of subsequent processing, the integrated phases $I(p)$ output by the three methods were compared directly, using the line-of-sight (LOS) mean deformation rate from contemporaneous SBAS-InSAR processing (hereafter, the deformation rate) as a reference (Fig. 11).

As shown in Fig. 11, the results of FC and LS integration are similar: although the landslide areas appear as high values, the signals clearly spread beyond the landslide boundaries, accompanied by artifacts of opposite sign in some surrounding areas (Fig. 11(a-1), (a-2), (b-1), (b-2)), blurring the boundary between landslide and background. This is because both methods smoothly distribute the gradient inconsistencies of real data into the surrounding areas. In contrast, the high values in the BiNI results (Fig. 11(a-3), (b-3)) are largely confined within the landslide boundaries, and their spatial patterns are consistent with the deformation rate (Fig. 11(a-4), (b-4)).

Table III quantitatively compares the three methods in terms of their correlation with the deformation rate and their agreement with the landslide boundary. For the former, the Pearson correlation coefficient $r$ was computed after reversing the sign of the integrated phase for directional consistency, both over the full area shown for each point in Fig. 11 (Overall $r$) and within the landslide boundary (Inside $r$). For the latter, IoU was computed between the landslide area and the pixels deviating by at least 50 rad from the median integrated phase outside the landslide boundary. BiNI achieves the best results on all metrics: at points 1 and 2, its Overall $r$ values are 0.707 and 0.838, respectively, clearly higher than those of the two baselines, and its IoU values are 71.84% and 62.19%, about twice those of the baselines.

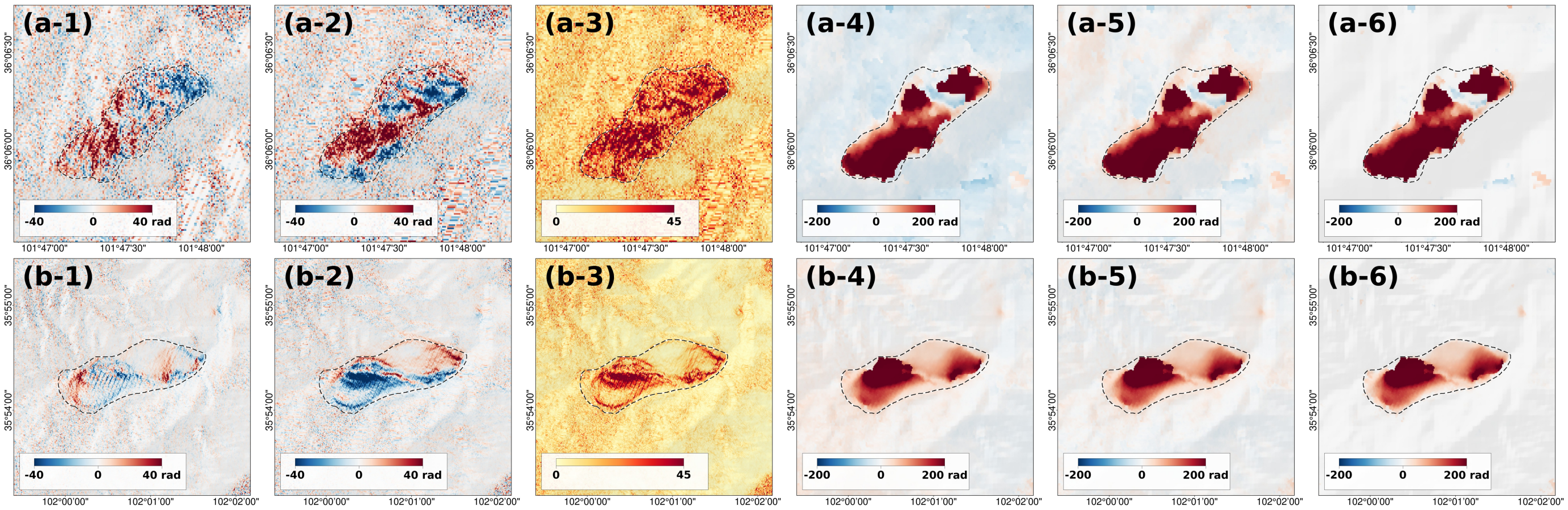

Fig. 9. Results of each processing stage for landslide hazard sites. (a) Point 1; (b) Point 2. Panels 1–6 show the east–west stacked phase gradient, north–south stacked phase gradient, gradient magnitude, integrated phase $I(p)$, residual phase $R(p)$ and deformation intensity $\Phi(p)$, respectively. Dashed lines indicate landslide boundaries interpreted from optical imagery.

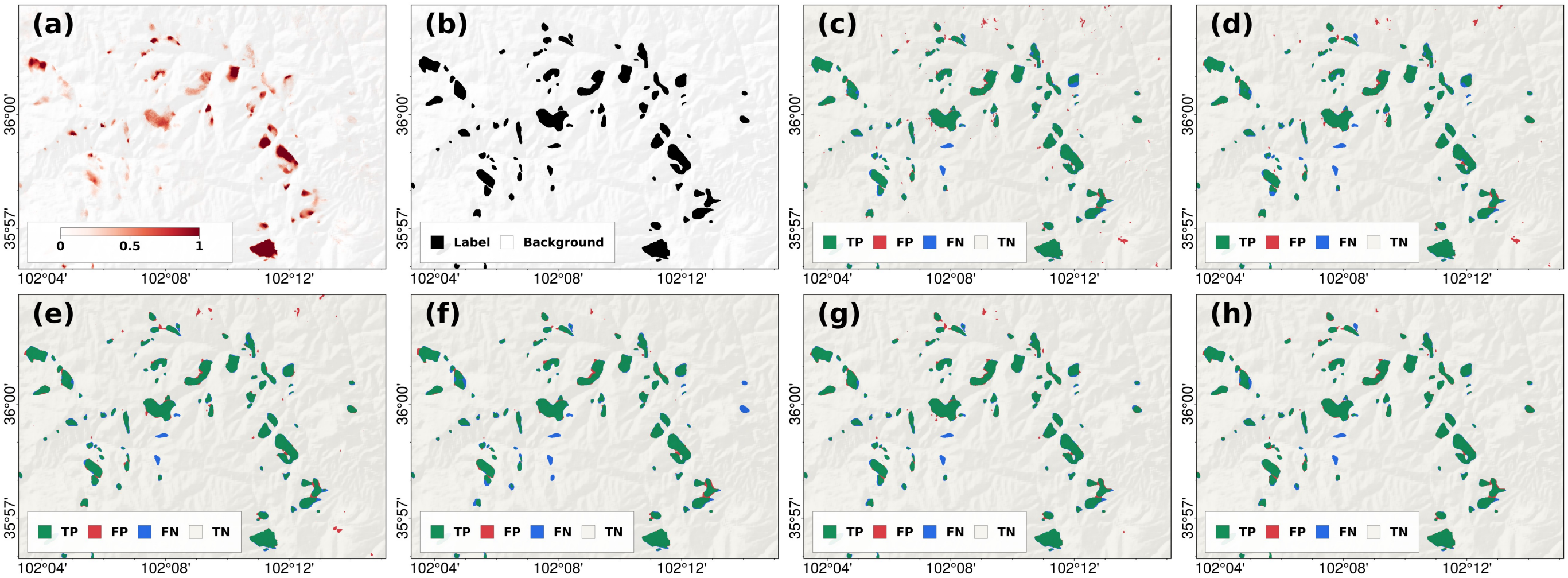

Fig. 10. Identification results of different models in the real-data evaluation area. (a) Normalized deformation intensity; (b) reference labels; (c) U-Net; (d) DeepLabV3+; (e) PSPNet; (f) YOLO26s-sem; (g) CCASeg-B0; (h) SegMAN-T. TP, FP, FN and TN denote true positives, false positives, false negatives and true negatives, respectively.

TABLE II
ACCURACY COMPARISON OF DIFFERENT MODELS ON THE SYNTHETIC TEST SET AND THE REAL-DATA EVALUATION AREA

| Model | Params (M) | GFLOPs | Test (%) | | | Real (%) | | |
|---|---|---|---|---|---|---|---|---|
| | | | **Precision** | **Recall** | **IoU** | **Precision** | **Recall** | **IoU** |
| U-Net | 31.037 | 96.192 | 96.03 | 94.75 | 91.18 | 91.25 | 86.41 | 79.80 |
| DeepLabV3+ | 43.576 | 87.991 | 96.31 | 95.94 | 92.54 | 92.48 | 85.89 | 80.28 |
| PSPNet | 48.962 | 89.203 | 97.47 | 96.50 | 94.14 | 91.97 | 87.43 | 81.23 |
| YOLO26s-sem | 6.498 | **2.723** | 96.91 | 96.21 | 93.35 | **93.86** | 85.37 | 80.85 |
| CCASeg-B0 | **6.194** | 3.080 | 97.66 | 96.72 | 94.53 | 93.55 | 87.97 | 82.94 |
| SegMAN-T | 6.378 | 2.904 | **98.32** | **98.62** | **96.99** | 93.57 | **89.71** | **84.50** |

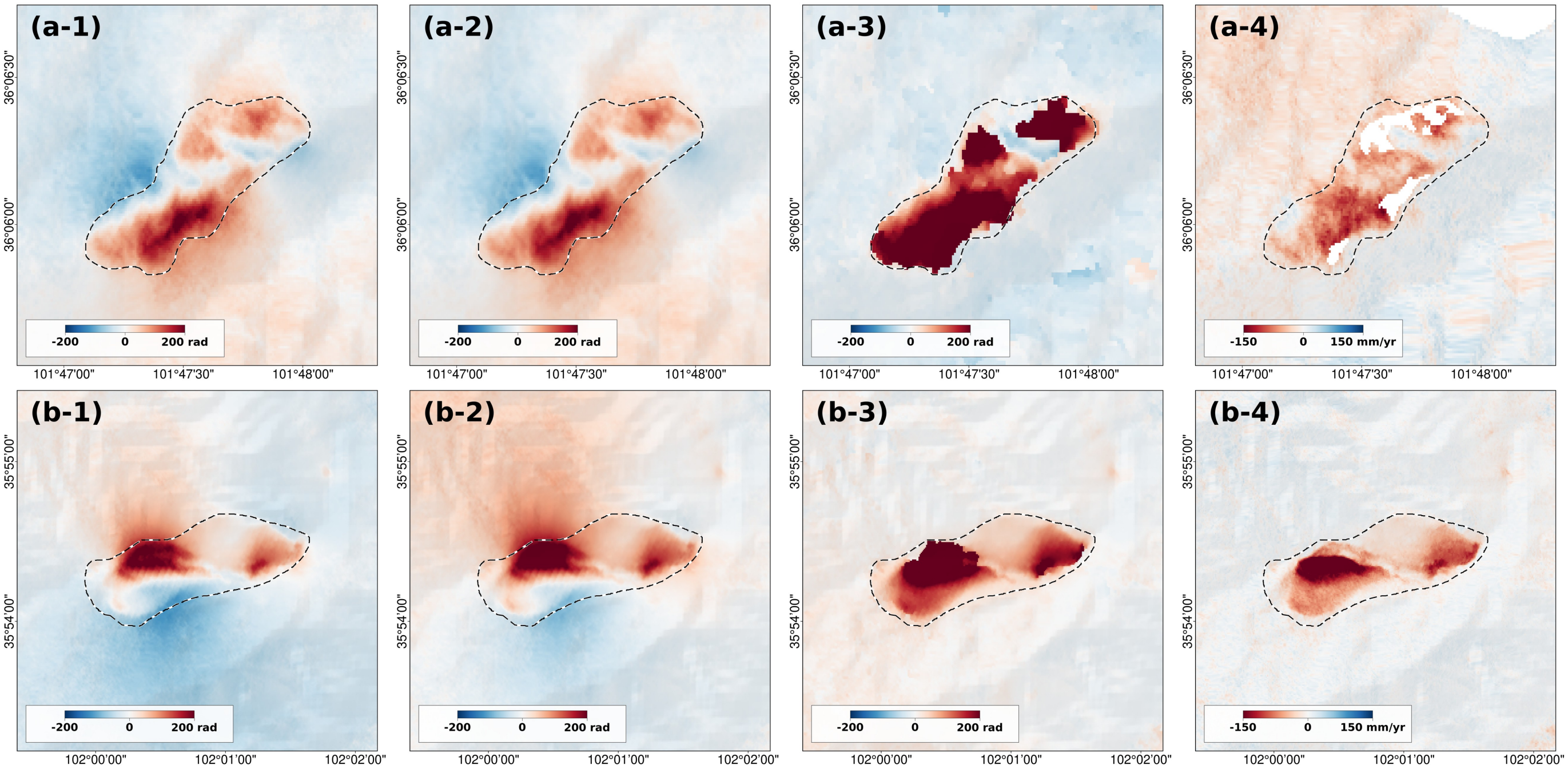

Fig. 11. Comparison of different integration methods with the deformation rate. (a) Point 1; (b) Point 2. Panels 1–3 show the integrated phases $I(p)$ obtained by FC, LS and BiNI integration, respectively, and panel 4 shows the contemporaneous deformation rate. Dashed lines indicate landslide boundaries.

TABLE III
QUANTITATIVE COMPARISON OF THE THREE INTEGRATION METHODS AT POINTS 1 AND 2

| Case | Method | Overall $r$ | Inside $r$ | IoU (%) |
| --- | --- | --- | --- | --- |
| | FC | 0.274 | 0.561 | 37.84 |
| Point 1 | LS | 0.244 | 0.557 | 36.96 |
| | BiNI | **0.707** | **0.682** | **71.84** |
| | FC | 0.524 | 0.598 | 29.15 |
| Point 2 | LS | 0.518 | 0.599 | 29.08 |
| | BiNI | **0.838** | **0.740** | **62.19** |

## *B. Influence of Background Removal Methods*

The large-scale background superimposed on the integrated phase $I(p)$ must be removed before identification, and the removal method affects how well local deformation signals are preserved. To evaluate this effect, DEM-based local background fitting was compared with a baseline, Gaussian high-pass filtering (Fig. 12), using the same integrated phase $I(p)$. The latter estimates the large-scale background by Gaussian low-pass filtering with a kernel standard deviation of 32 pixels and then subtracts it from the integrated phase to obtain the Gaussian high-pass residual $R_{\mathrm{HP}}(p)$.

As shown in Fig. 12, the background phases estimated by the two methods differ markedly. DEM fitting uses elevation as the explanatory variable and reduces the influence of deformation outliers through robust regression, so its background phase (Fig. 12(b)) mainly reflects large-scale topography-related undulations. In contrast, Gaussian low-pass filtering smooths the phase only according to spatial scale, and its background phase (Fig. 12(c)) also shows positive regions at local deformation areas, indicating that part of the local phase is absorbed into the background. Accordingly, the residual phase $R(p)$ (Fig. 12(d)) preserves the amplitude and shape of local deformation areas well, whereas in the Gaussian high-pass residual $R_{\mathrm{HP}}(p)$ (Fig. 12(e)) their amplitudes are markedly reduced and distinct negative halos appear around them.

The profiles in the black box further illustrate this difference. Along profiles A–A′ and B–B′, the peaks of the integrated phase $I(p)$ are 270.8 rad and 282.7 rad, respectively; after DEM-based background removal, the peaks are 280.0 rad and 292.1 rad with unchanged peak positions, whereas after Gaussian high-pass filtering they drop to 202.8 rad and 203.2 rad, 25.1% and 28.1% lower than the original phase. Meanwhile, the Gaussian high-pass residual forms distinct negative troughs on both sides of the deformation area, with minima of −77.0 rad and −51.1 rad, whereas the minima after DEM-based background removal are only −5.6 rad and −10.0 rad. This is because the spatial scale of this deformation area is comparable to that of the Gaussian kernel; the high values within the deformation area raise the weighted average and are thus partly absorbed into the low-pass background, and at the edges of the deformation area, nearby high values raise the background estimate, producing negative halos after subtraction.

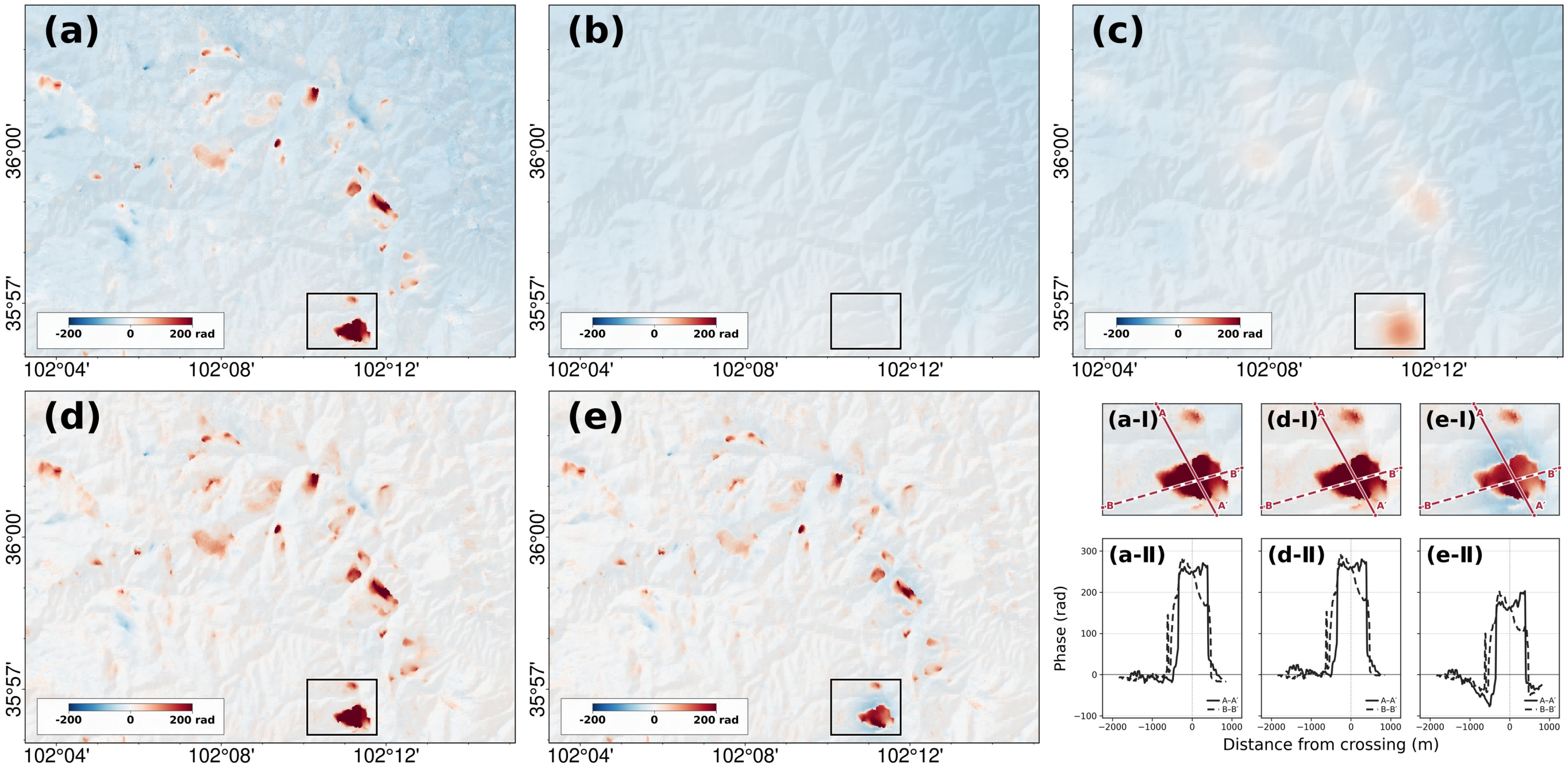

Fig. 12. Comparison of DEM fitting and Gaussian high-pass filtering for background removal. (a) Integrated phase $I(p)$; (b) background phase from DEM fitting; (c) Gaussian low-pass background phase; (d) residual phase $R(p)$ after DEM fitting; (e) Gaussian high-pass residual $R_{\mathrm{HP}}(p)$. The lower right shows an enlargement of the black box, with profiles of (a), (d) and (e) along A–A′ and B–B′.

## *C. Regional Landslide Hazard Mapping*

To test the applicability of the proposed method at the regional scale, the workflow was applied to the entire study area. Deformation intensities were computed separately for the ascending and descending interferogram series (Fig. 13). Because the terrain in the study area is highly rugged, some steep slopes are affected by layover and shadow caused by the side-looking SAR geometry [58]. These layover and shadow areas, which account for about 1.11% and 0.11% of the ascending data and 1.76% and 0.05% of the descending data, respectively, were masked out.

The ascending and descending deformation intensities were then clipped to the study area, and pixel-wise identification was performed using the SegMAN-T model trained on synthetic samples. Since creeping landslides mainly develop on slopes above a certain gradient, 8-connected components with a mean slope below 5° were removed from the identification results. Finally, 445 landslide hazards with an area of about 79.89 $km^2$ were identified from the ascending data and 343 with an area of about 67.06 $km^2$ from the descending data (Fig. 14), with broadly similar distributions at the regional scale.

Four typical landslide hazards (red boxes 1–4 in Fig. 14) were examined with optical imagery and the deformation rate to compare the two orbits in detail (Fig. 15). Hazard (a) extends as an elongated north–south body along one side of a gully from the slope crest to the toe, with dense gullies on the slope surface. Hazard (b) consists of two main blocks in the north and south, with several parallel gullies on the slope surface. Hazard (c) is located on a slope that has been terraced, with villages above it and a smaller hazard to its north. Hazard (d) lies on a steep valley slope trending NW–SE, with exposed rock and soil and deeply incised gullies.

All four hazards appear as distinct anomalies in both the ascending and descending data, and the deformation intensity and deformation rate show consistent spatial patterns. However, the extents identified from the two orbits agree to different degrees. For hazards (a) and (c), they are largely consistent, except that the northern block of (c) is slightly smaller in the descending result. For hazard (b), both orbits identify the two main blocks, while the ascending result also includes several small patches around them. For hazard (d), the phase and rate signals are markedly weaker in the descending data, and the descending result captures only the northern part of the slope and a small southern area, missing the middle section. These differences mainly arise from the different imaging geometries of the two orbits. Therefore, a single orbit can hardly identify all landslide hazards in the region, and the ascending and descending results need to be combined.

Accordingly, the binary masks of the ascending and descending results were merged by union, yielding 589 landslide hazards with a total area of about 112.29 $km^2$ (Fig. 16(a)). The merged area is about 40.6% and 67.4% larger than the ascending and descending areas alone, respectively, and only about 34.66 $km^2$ of it was identified by both orbits, indicating that the two results are complementary. To analyze the spatial distribution of landslide hazards, the landslide number density (LND) and landslide area percentage (LAP) were computed from the merged results with a search radius of 15 km.

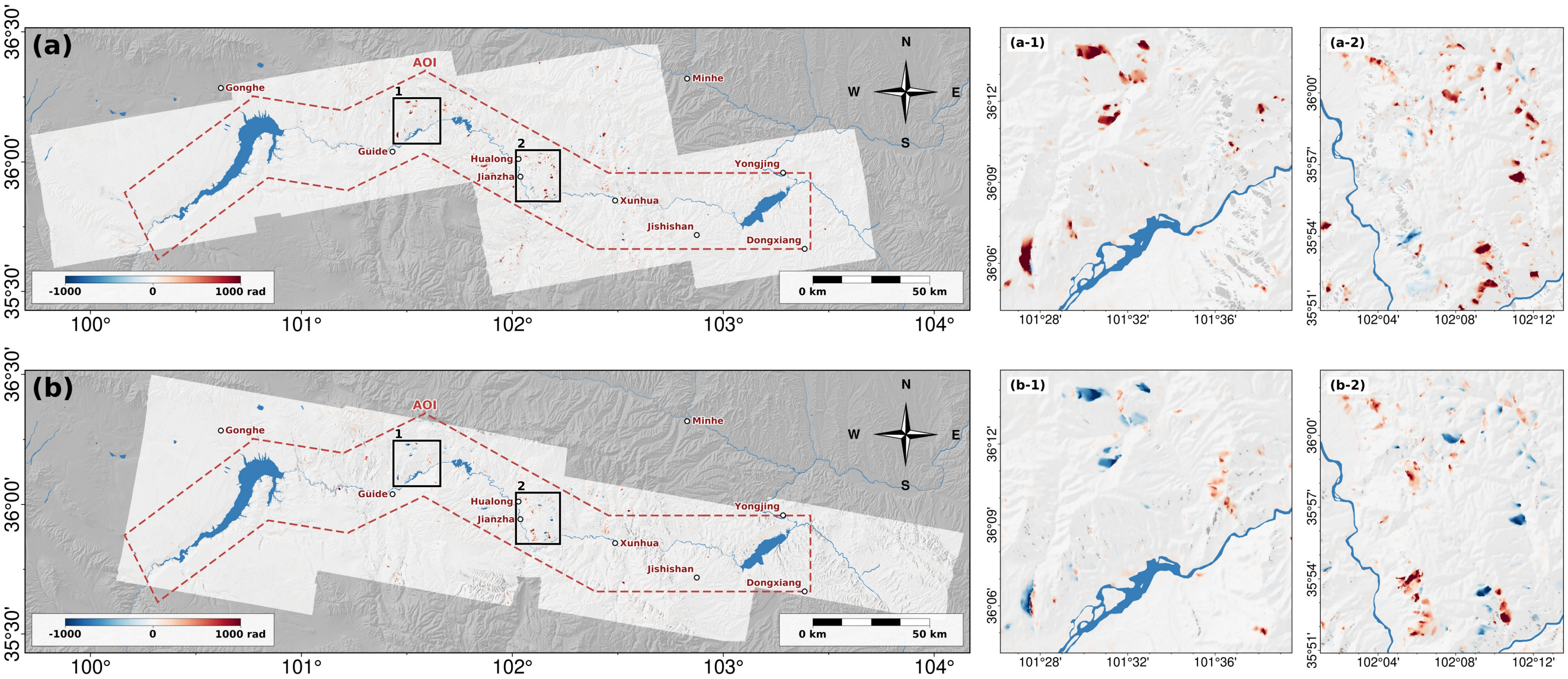

Fig. 13. Ascending and descending deformation intensities in the study area. (a) Ascending; (b) descending; (a-1), (a-2) and (b-1), (b-2) are enlargements of boxes 1 and 2, respectively.

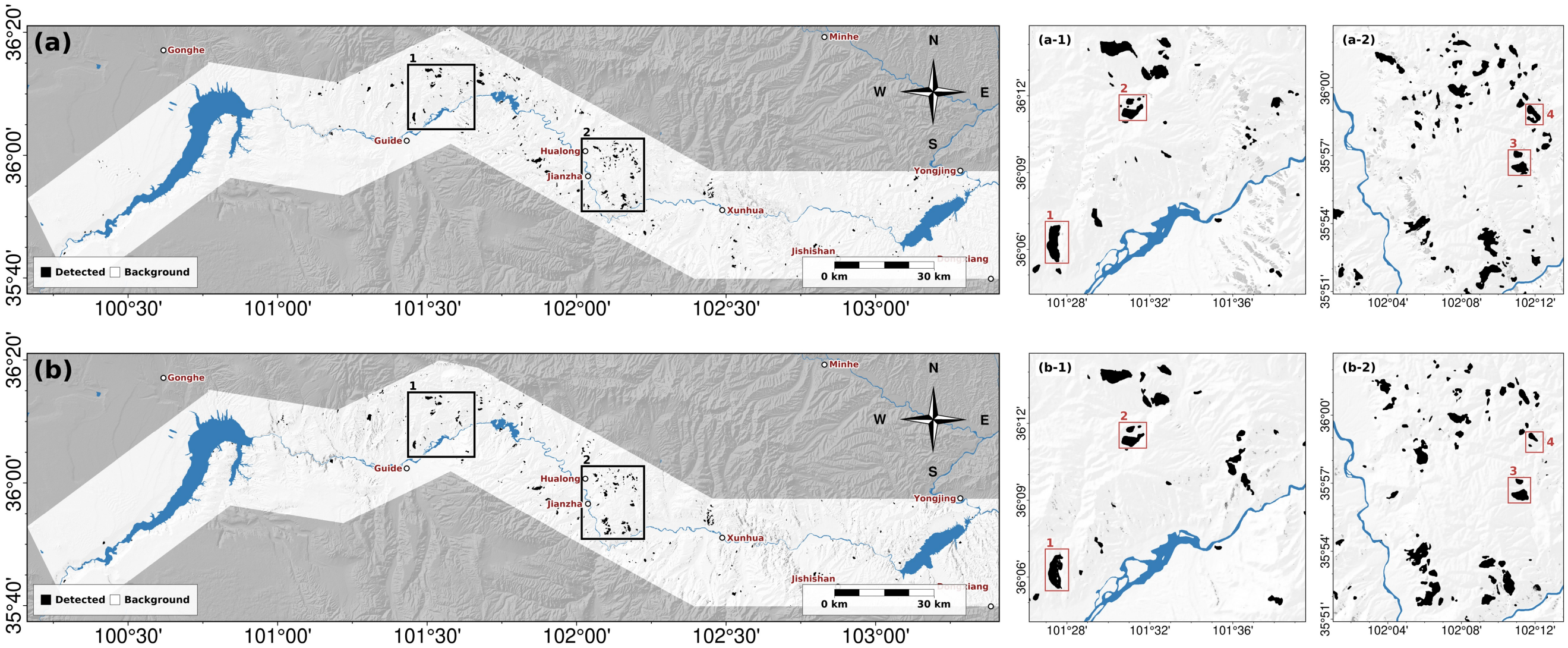

Fig. 14. Automatic identification results of landslide hazards from ascending and descending data in the study area. (a) Ascending; (b) descending; (a-1), (a-2) and (b-1), (b-2) are enlargements of boxes 1 and 2, respectively. Red boxes 1–4 mark the landslide hazards shown in Fig. 15.

As shown in Fig. 16(b), (c), the two indicators show broadly consistent spatial patterns: high values are concentrated in the middle of the study area, from the Lijiaxia reservoir to the Gongboxia Hydropower Station, and a secondary high-value zone exists northwest of Lijiaxia, whereas the Longyangxia and Liujiaxia reservoir areas show markedly lower densities. A comparison with the regional fault distribution shows that the high-density zone lies mainly between the Lajishan fault zone and the Xi Qinling–Jishishan fault zone and extends along the NW–SE-trending faults.

## *D. Potential of Public Interferometric Products for Regional Landslide Mapping*

The COMET-LiCS platform continuously releases Sentinel-1 interferometric products covering the major tectonically active regions worldwide [59], [60], [61], [62], providing an opportunity for large-scale deformation monitoring. To test the proposed method on such products, we used the LiCSAR ascending frame 128A_05371_131313, which covers most of the study area and the same period as the self-processed data (January 2017 to June 2023), with a geocoded grid spacing of about 100 m.

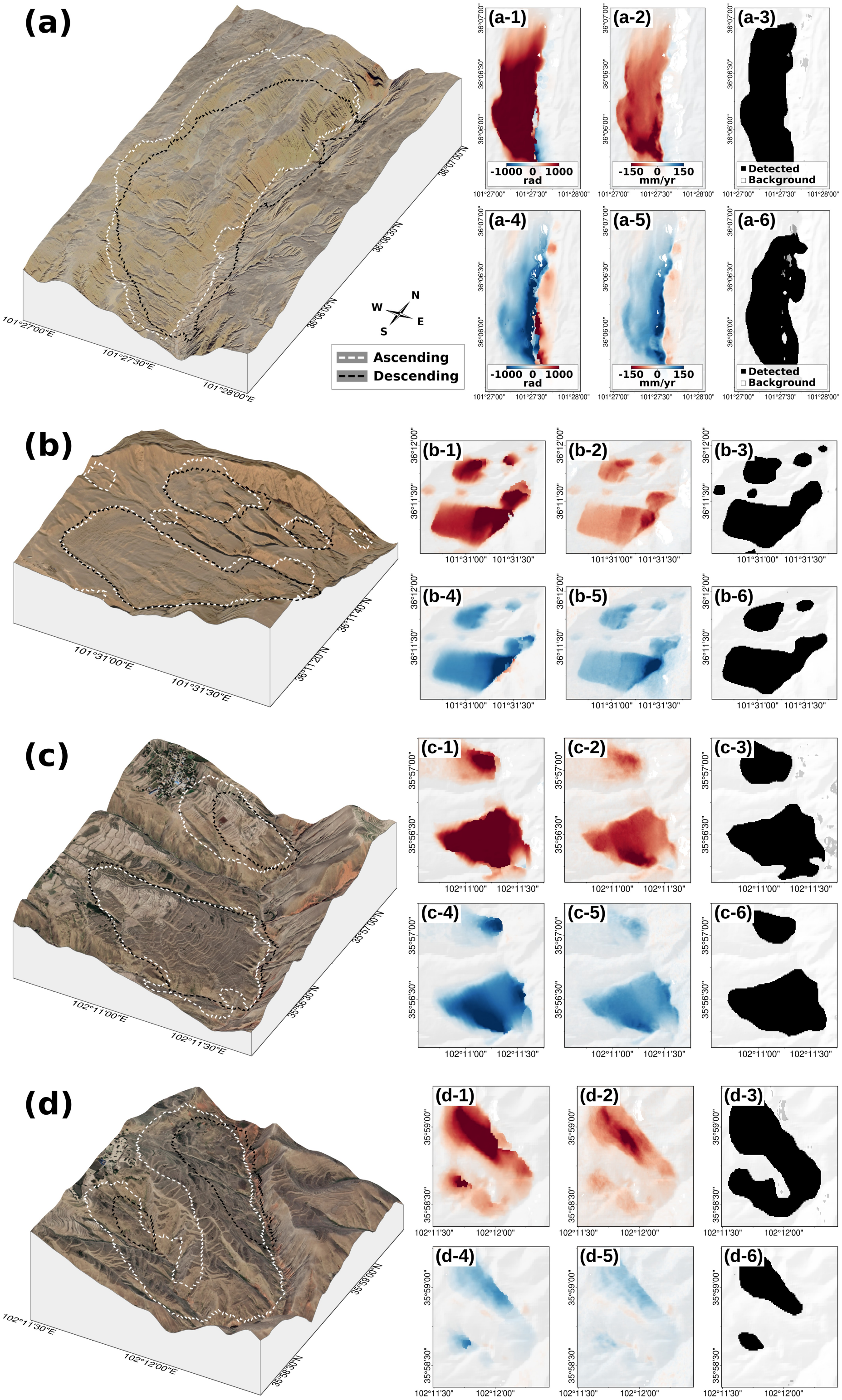

Fig. 15. Details of typical landslide hazard identification. (a)–(d) correspond to landslide hazards 1–4 in Fig. 14. Left: 3-D optical imagery, with white and black dashed lines indicating the outer boundaries of the ascending and descending identification results, respectively. Right: panels 1–3 show the ascending deformation intensity, deformation rate and identification result, and panels 4–6 show the corresponding descending results.

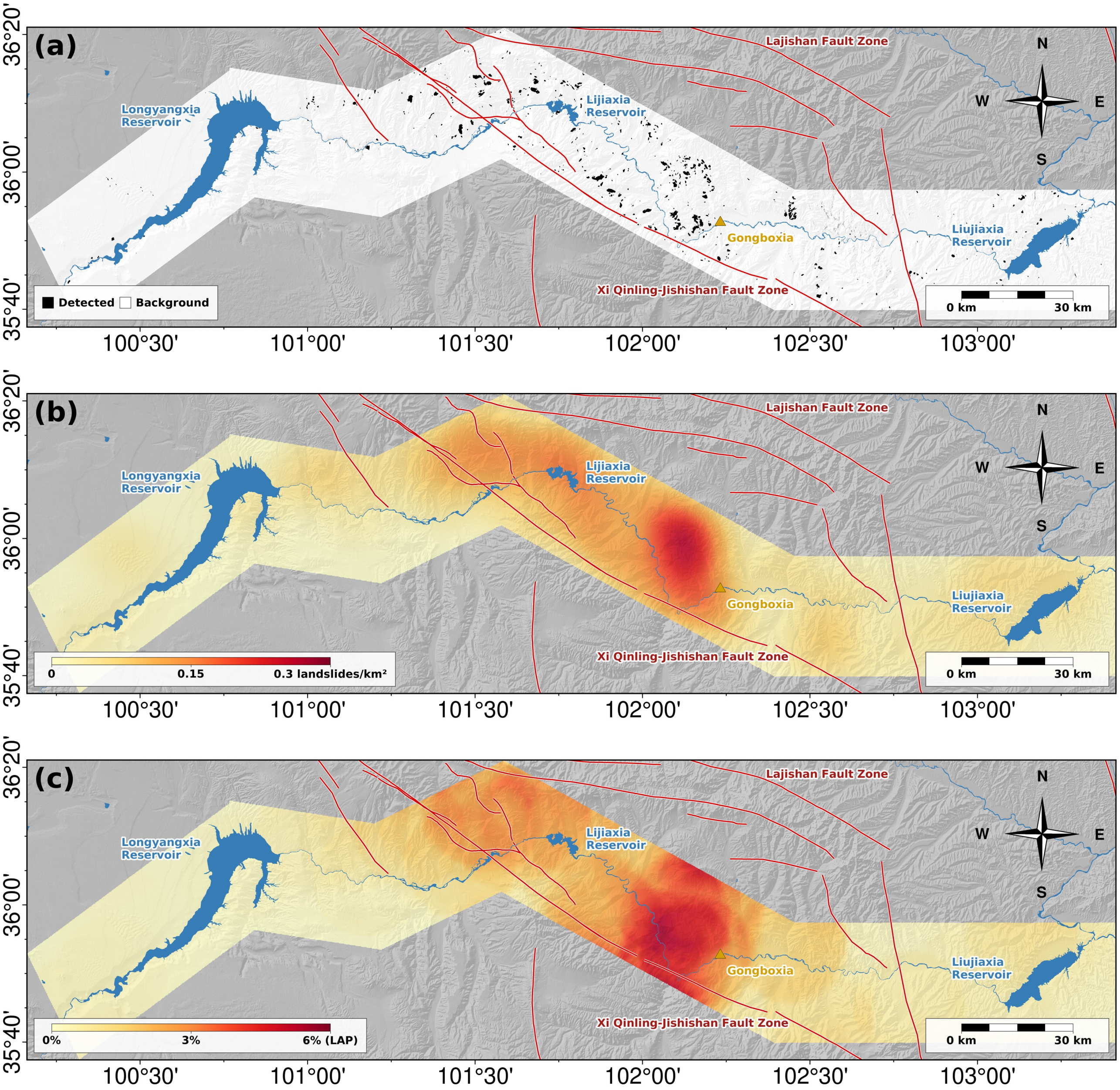

Fig. 16. Identification results and spatial distribution of landslide hazards in the study area. (a) Union of ascending and descending results; (b) landslide number density (LND); (c) landslide area percentage (LAP). Red solid lines indicate fault zones, and the triangle indicates the Gongboxia Hydropower Station.

Fig. 17 shows the LiCSAR-based results. The integrated phase $I(p)$ (Fig. 17(a)) contains an obvious large-scale background trend, higher in the southwest and lower in the northeast; after background removal and posterior weighting, the background in the deformation intensity $\Phi(p)$ (Fig. 17(b)) is effectively suppressed and local deformation areas stand out. In boxes 1 and 2, the spatial distribution of deformation areas is generally consistent with that from the self-processed ascending data (Fig. 17(1-I), (1-III), (2-I), (2-III)), and the identified objects from both are shown in Fig. 17(1-II), (1-IV), (2-II), (2-IV). However, owing to the coarser resolution of LiCSAR products, object boundaries are blurrier, and small deformation areas are often merged or missed. Consequently, the number of identified objects is only 20%–25% of that from the self-processed data, whereas their mean area is about 6–8 times as large and their total area is about 49%–67% larger (Table IV).

Overall, limited by spatial resolution, public interferometric products are unsuitable for direct use in landslide hazard inventories, but they can reflect the regional distribution of landslide hazards. Combining them with the proposed method is therefore expected to enable rapid, low-cost screening over large areas and help select key areas for detailed investigation.

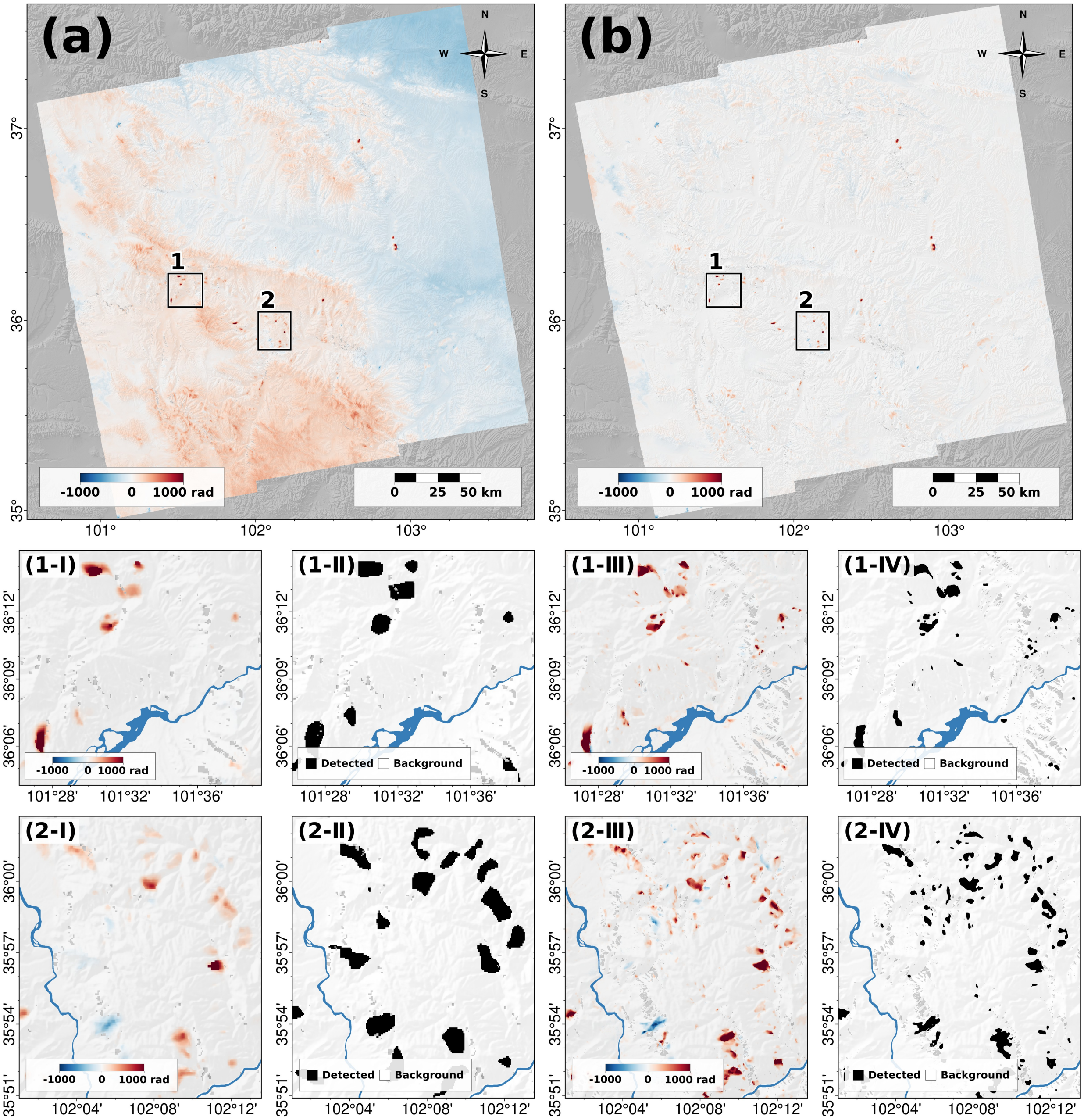

Fig. 17. Identification results based on LiCSAR products and comparison with self-processed results. (a) Integrated phase $I(p)$ of LiCSAR frame 128A_05371_131313; (b) deformation intensity $\Phi(p)$. Panels 1 and 2 are enlargements of boxes 1 and 2; I and II show the deformation intensity and identification results from LiCSAR products, and III and IV show those from self-processed (ascending) data.

TABLE IV
STATISTICS OF IDENTIFICATION RESULTS FROM LICSAR PRODUCTS AND SELF-PROCESSED DATA IN BOXES 1 AND 2

| Area | Data | Number | Total area ($km^2$) | Mean area ($km^2$) |
| --- | --- | --- | --- | --- |
| Box 1 | LiCSAR | 10 | 14.89 | 1.49 |
| | Self-processed | 40 | 9.99 | 0.25 |
| Box 2 | LiCSAR | 19 | 34.68 | 1.83 |
| | Self-processed | 95 | 20.71 | 0.22 |

## *E. Advantages and Limitations*

We further compared the proposed method with optical visual interpretation, MT-InSAR and PGS in identifying creeping landslide hazards (Table V). Overall, the proposed method offers three main advantages. First, in terms of detection capability, it relies on deformation signals and can therefore detect hazards still in a slow-deformation stage, which are difficult to identify with optical visual interpretation. Second, in terms of processing efficiency, it avoids pair-by-pair phase unwrapping and thus reduces computational and labor costs compared with MT-InSAR. For the data processed in this study, excluding the interferogram generation time common to both methods, computing the ascending and descending deformation intensities took about 2.36 h in total, whereas deriving the deformation rates with SBAS-InSAR took about 266.63 h, of which about 195.86 h (73.46%) was spent on phase unwrapping. Computing the deformation intensity thus required only 0.89% of the SBAS-InSAR processing time. Moreover, owing to the efficient segmentation model, identifying landslide hazards from the ascending and descending deformation intensities took only 3.71 min. Third, in terms of data representation, it recovers both the boundaries and the interior deformation of slopes, yielding more distinct landslide features than PGS and making the deformation intensity more suitable as input for automatic identification. In addition, the model trained on synthetic samples can be transferred directly to real data without manual annotation for training.

Nevertheless, the proposed method still has the following limitations. The physical meaning of the deformation intensity is limited. The deformation intensity is obtained by stacking and integrating wrapped phase gradients; although its spatial pattern resembles the deformation rate, it cannot be directly interpreted as displacement or velocity and contains no information on temporal evolution. Hence, it cannot replace the quantitative characterization of landslide motion by MT-InSAR. The proposed method is therefore better positioned as a rapid screening tool for regional deformation areas. For hazards requiring close attention, their bounding polygons with a buffer can be extracted, and MT-InSAR time-series analysis can be performed only within these local areas, avoiding full-scene processing and substantially reducing computational cost.

TABLE V
COMPARISON OF DIFFERENT METHODS FOR IDENTIFYING CREEPING LANDSLIDE HAZARDS

| **Aspect** | **Optical visual interpretation** | **InSAR** | | |
| --- | --- | --- | --- | --- |
| | | **MT-InSAR** | **PGS** | **Ours** |
| Detection basis | Surface damage and geomorphological features | Deformation rate and time series | Stacked phase gradients | Deformation intensity |
| Sensitivity to slow deformation | Low | High | Moderate | High |
| Imaging conditions | Daytime, low cloud cover | All-day, all-weather | | |
| Time and computational cost | High (manual interpretation) | High (computing) | Low (computing) | Low (computing) |
| Pixel-level identification | Feasible | Feasible | Difficult | Feasible |
| Temporal evolution | Limited | Available | Not available | Not available |

The identification results may be affected by the normalization scheme. To reduce the difference in numerical scale between synthetic samples and real data, the network input was normalized to $[0, 1]$ using the 99.9th percentile as the upper bound. However, the choice of upper bound changes the stretching range of the data and thus may cause local differences in identification results. Moreover, the synthetic samples may not fully reproduce the numerical distribution of real data. In the future, generative methods such as diffusion models could be introduced to simulate deformation intensities closer to the real distribution, improving the consistency between synthetic samples and real data.

Identified objects do not correspond one-to-one to individual landslides. A single landslide may be identified as several adjacent identified objects, and several adjacent landslides may be merged into one identified object. Therefore, the number of identified objects does not directly represent the number of creeping landslides and is better regarded as an indication of landslide hazard areas. Distinguishing individual landslides and obtaining precise boundaries still require interpretation with optical imagery and topographic data.

## VI. CONCLUSIONS

We proposed an automatic identification method for creeping landslide hazards based on the integration of stacked wrapped phase gradients and applied it to the Longyangxia–Liujiaxia reach of the upper Yellow River. First, an unwrapping-free deformation intensity inversion method was designed, which stacks wrapped phase gradients, performs edge-preserving integration, removes the elevation-related background phase and weights the residual phase by posterior probability to directly obtain a deformation intensity characterizing slow deformation activity. Experiments show that the method suppresses the background phase while preserving landslide shapes relatively completely. Second, a synthetic sample generation strategy using IFFI landslide outlines as morphological constraints was proposed, enabling the segmentation model to be trained without manual annotation; the trained model transfers effectively to the real deformation intensity. In the regional application, 589 creeping landslide hazards with a total area of about 112.29 $km^2$ were identified by combining ascending and descending results. Finally, the potential of public interferometric products for regional landslide hazard mapping was explored, providing a low-cost and feasible approach for rapidly screening the regional distribution of landslide hazards over large areas.

## ACKNOWLEDGMENT

The authors thank the Alaska Satellite Facility (ASF) for providing the Sentinel-1 imagery and the U.S. Geological

Survey for the SRTM DEM. This article contains modified Copernicus Sentinel data (2017–2023), processed by ESA. LiCSAR contains modified Copernicus Sentinel data (2017–2023) analysed by the Centre for the Observation and Modelling of Earthquakes, Volcanoes and Tectonics (COMET). LiCSAR uses JASMIN, the UK’s collaborative data analysis environment (http://jasmin.ac.uk). GPT-6.3 Astra was used to refine the language and improve the readability of the manuscript. The authors reviewed and edited the text and take full responsibility for its content.